\documentclass[lettersize,onecolumn]{IEEEtran}
\usepackage{amsmath,amssymb,amsfonts,amsthm}
\usepackage{mathtools}
\usepackage{mathrsfs}
\usepackage{amscd}
\usepackage{bm}
\usepackage{wrapfig}
\usepackage{enumitem}
\usepackage{threeparttable}
\usepackage{algorithm}
\usepackage{algorithmic} 
\usepackage{array}
\newcolumntype{L}[1]{>{\raggedright\arraybackslash}m{#1}}
\usepackage{booktabs}
\usepackage{multirow}
\usepackage{multicol}

\usepackage{graphicx}
\usepackage[caption=false,font=normalsize,labelfont=sf,textfont=sf]{subfig}
\usepackage[export]{adjustbox}

\usepackage{tikz}
\usepackage{pgfplots}
\pgfplotsset{compat=1.18}
\usetikzlibrary{calc}
\usepgfplotslibrary{groupplots}

\usepackage{textcomp}
\usepackage{dblfloatfix}
\usepackage{url}
\usepackage{microtype}
\usepackage{xcolor}
\usepackage{soul}
\usepackage{placeins}
\usepackage{float}
\usepackage{indentfirst}
\usepackage{verbatim}
\usepackage{balance}

\usepackage{cite}

\usepackage{hyperref}

\newtheorem{theorem}{Theorem}
\newtheorem{corollary}[theorem]{Corollary}
\newtheorem{lemma}[theorem]{Lemma}
\newtheorem{proposition}[theorem]{Proposition}
\newtheorem{assumption}[theorem]{Assumption}
\newtheorem{definition}[theorem]{Definition}
\newtheorem{remark}[theorem]{Remark}

\newcommand{\E}{\mathbb{E}}

\def\R{\mathbb{R}}

\def\N{\mathcal{N}}
\def\X{\mathcal{X}}

\def\A{\mathcal{A}}

\def\ba{\mathbf{a}}

\def\bc{\mathbf{c}}
\def\bh{\mathbf{h}}

\def\bu{\mathbf{u}}

\def\bx{\mathbf{x}}

\def\bA{\mathbf{A}}

\def\bfI{\mathbf{I}}

\def\O{\mathcal{O}}

\def\0{\mathbf{0}}

\begin{document}

\title{Learning Theory of Mini-Batch SGD for Two-Layer Kolmogorov--Arnold Networks}

\author{Puyu Wang, Junyu Zhou, Philipp Liznerski, Yunwen Lei, Marius Kloft
\thanks{This work has been submitted to the IEEE for possible publication. Copyright may be transferred without notice, after which this version may no longer be accessible.}
\thanks{P. Wang, P. Liznerski and M. Kloft are with the Department of Computer Science, RPTU Kaiserslautern-Landau, Kaiserslautern, Germany; J. Zhou is with the Mathematical Institute for Machine Learning and Data Science, Catholic University of Eichst\"att-Ingolstadt, Ingolstadt, Germany; Y. Lei is with the Department of Mathematics, The University of Hong Kong, Hong Kong, China
(e-mail: wangpuyu1026@gmail.com; junyu.zhou@ku.de; liznerski@cs.uni-kl.de; leiyw@hku.hk; kloft@cs.uni-kl.de).}}

\pagestyle{plain}
\maketitle
\thispagestyle{plain}

\begin{abstract}
In this paper, we develop a unified learning theory for mini-batch stochastic gradient descent with two-layer Kolmogorov--Arnold Networks, covering the entire range of batch sizes, including standard stochastic gradient descent and full-batch gradient descent as special cases.
We establish general reference-point bounds for both optimization and population risk. The analysis combines refined control of stochastic gradient fluctuations, which ensures trajectory localization, with localized on-average argument stability for the population risk. 
Under neural tangent kernel separability with margin $\gamma$, we obtain a high-probability optimization bound of order $\widetilde{\mathcal O}(1/(\gamma^2\eta T))$, where $\eta$ is the step size and $T$ is the number of iterations, and a population risk bound of order $\widetilde{\mathcal O}(1/(\gamma^2n))$ when $\eta T\gtrsim n$, where $n$ is the sample size.
Both guarantees hold for every batch size with a network width that is polylogarithmic in $n$.
We further investigate how the batch size affects the admissible step size, the iteration complexity, and the sample-gradient complexity, identifying a critical batch-size scale $B^*$ that grows logarithmically with $T$.
Below this scale, increasing the batch size reduces the iteration complexity bound without changing the order of the sample-gradient complexity bound.
Beyond this scale, the iteration complexity bound saturates, while the sample-gradient complexity bound increases with the batch size.
Experiments on synthetic data and MNIST show trends consistent with our theoretical findings.
\end{abstract}


\section{Introduction}\label{sec:introduction}

\IEEEPARstart{K}{olmogorov--Arnold Networks} (KANs) \cite{liu2025kan} have recently emerged as a structured alternative to standard multilayer perceptrons. Instead of applying fixed activation functions at the nodes, KANs associate learnable univariate functions with the edges of the network. This architectural structure has shown promising empirical performance in scientific computing, time-series forecasting, and molecular and biological applications \cite{LiMolecular,CherednichenkoP25,shukla2024comprehensive,patra2025physics,wang2025kolmogorov,vaca2024kolmogorov}.

Despite this empirical progress, the behavior of gradient-based training for KANs remains insufficiently understood. Most theoretical studies concern expressivity, approximation, or algorithm-independent generalization properties, and therefore do not directly explain the behavior of the predictors produced by a concrete training algorithm \cite{zhang2025generalization,liu2025rate,li2025generalization,wang2025expressiveness}. Existing optimization analyses mainly consider gradient-based methods under positive-definiteness assumptions on the neural tangent kernel (NTK) Gram matrix for regression \cite{gao2025convergence,eshtehardian2026convergence}, often with network widths that depend polynomially on the sample size $n$. In particular, the mini-batch stochastic gradient descent (SGD) analysis in \cite{gao2025convergence} provides an event-restricted expectation bound rather than a high-probability optimization guarantee. Recent work has investigated clipped and projected mini-batch SGD for classification in the context of differential privacy \cite{wang2026dp}. Even in its non-private specialization, the optimization bound contains additional stochastic error terms, and the fast population risk rate requires joint restrictions on the batch size, step size, and iteration numbers. A unified analysis of standard mini-batch SGD without clipping or projection, covering optimization and population risks across the full range of batch sizes, is still missing.

This motivates two questions: whether standard mini-batch SGD can achieve optimization and population risk guarantees uniformly over $B\in[n]$, and how the batch size affects computational cost. Increasing the batch size may allow larger step sizes and fewer iterations, but also increases the computational cost per iteration. Understanding this trade-off requires a unified analysis of learning guarantees and computational complexity across batch sizes.

In this paper, we address both questions for mini-batch SGD with two-layer KANs for classification. Unlike full-batch gradient descent (GD), mini-batch SGD introduces stochastic gradient fluctuations whose variance and magnitude depend on the batch size. Establishing a high-probability optimization bound requires controlling the accumulation of these fluctuations along the training trajectory, taking into account their dependence on the batch size, step size, and number of iterations. A direct application of the Azuma--Hoeffding inequality introduces an additional error term of order $1/\sqrt{T}$, preventing the desired $1/(\eta T)$ optimization rate. Moreover, the nonconvexity of KANs requires ensuring that the stochastic iterates remain within neighborhoods where local smoothness and Lipschitz bounds hold. The population risk analysis further requires controlling the stability of trajectories trained on neighboring datasets. To address these challenges, we develop a reference-point analysis that exploits the self-boundedness of the loss and Freedman's inequality to control stochastic fluctuations and establish trajectory localization. Building on this localization, we employ a loss-dependent localized on-average argument stability analysis to obtain sharper population risk guarantees. Finally, we derive batch-dependent step-size conditions and computational complexity bounds to quantify the trade-off between iteration complexity and sample-gradient complexity.

Our main contributions are summarized as follows.

\begin{itemize}

\item We establish a general reference-point optimization bound for mini-batch SGD with two-layer KANs that holds for every batch size $B\in[n]$. Under NTK separability with margin $\gamma$, it yields a high-probability optimization bound of order $\widetilde{\mathcal O}(1/(\gamma^2\eta T))$ with a network width polylogarithmic in $n$.

\item We establish a general reference-point population risk bound for mini-batch SGD. Under NTK separability, every batch size achieves the fast rate $\widetilde{\mathcal O}(1/(\gamma^2 n))$ when $\eta T\gtrsim n$. For full-batch GD, this improves the dependence on the NTK margin from $\gamma^{-4}$ in \cite{wang2026optimization} to $\gamma^{-2}$.

\item Our sufficient complexity bounds reveal a critical batch-size scale $B^*$ that is logarithmic in $T$. Below this scale, increasing $B$ reduces the sufficient number of iterations without changing the order of the sample-gradient complexity bound. Beyond this scale, the sufficient iteration budget saturates, while the sample-gradient complexity bound increases with $B$.

\end{itemize}

A comparison with existing results is provided in Table~\ref{tab:comparison}. A preliminary version of this work appeared in \cite{wang2026optimization}, which studied full-batch GD. The present work develops a general analysis of standard mini-batch SGD, covering both SGD and GD as special cases, sharpens the population risk guarantee even in the full-batch setting, and investigates the computational role of the batch size.

\begin{table*}[t]
\centering
\begin{threeparttable}
\caption{Comparison with existing results for two-layer KANs.
Dependence on $d$, $p$ and logarithmic factors is suppressed, and $\lambda_0$ denotes the smallest eigenvalue of the expected NTK Gram matrix.}
\label{tab:comparison}
\footnotesize
\setlength{\tabcolsep}{6pt}
\begin{tabular}{llll L{1.4cm} L{1.4cm} ll}
\toprule
Work & Problem & Assumption & Trained layers & Batch size & Width $m$ & Optimization risk & Population risk \\
\midrule
\cite{gao2025convergence}
 & regression & $\lambda_0>0$ & both layers & $B\in[n]$
 & $\mathrm{poly}(n)$
 & linear\tnote{*} & --- \\
\addlinespace
\cite{eshtehardian2026convergence}
 & regression & $\lambda_0>0$ & first layer & $B=n$
 & $\mathrm{poly}(n)$
 & linear & --- \\
\addlinespace
\cite{wang2026optimization}
 & classification & NTK separability & both layers & $B=n$
 & $\mathrm{polylog}(n)$
 & $\widetilde{\O}\big(\frac{1}{\gamma^2\eta T}\big)$
 & $\widetilde{\O}\big(\frac{1}{\gamma^4 n}\big)$ \\
\addlinespace
\cite{wang2026dp}\tnote{$\dagger$}
 & classification & NTK separability & first layer & $B\lesssim\gamma\sqrt n$
 & $\mathrm{polylog}(n)$
 & $\widetilde{\O}\big(\frac{1}{\gamma^2\eta T}+\frac{1}{\gamma\sqrt{BT}}+\frac{\eta}{B}\big)$
 & $\widetilde{\O}\big(\frac{1}{\gamma^2 n}\big)$ \\
\midrule
This work
 & classification & NTK separability & both layers & $B\in[n]$
 & $\mathrm{polylog}(n)$
 & $\widetilde{\O}\big(\frac{1}{\gamma^2\eta T}\big)$
 & $\widetilde{\O}\big(\frac{1}{\gamma^2 n}\big)$ \\
\bottomrule
\end{tabular}
\begin{tablenotes}[flushleft]
\footnotesize
\item[] $^{*}$Linear convergence w.h.p.\ for full-batch GD, and linear convergence in event-restricted expectation for mini-batch SGD, where the event holds with high probability. $^{\dagger}$Mini-batch SGD with gradient clipping and projection; the displayed batch-size condition is part of a sufficient parameter regime attaining the stated population risk rate.
\end{tablenotes}
\end{threeparttable}
\end{table*}

\subsection{Related Work}\label{sec:relatedwork}
In this section, we review theoretical studies of KANs and related optimization and generalization analyses for fully connected neural networks.

\medskip

\noindent\textit{Theoretical Analysis of KANs.}
Most existing theoretical studies of KANs focus on expressivity, approximation, or algorithm-independent generalization bounds \cite{zhang2025generalization,liu2025rate,li2025generalization,wang2025expressiveness}. These results describe properties of the function class represented by KANs, but do not directly provide guarantees for the predictors produced by gradient-based training. 
The gradient-based analyses most closely related to ours are \cite{gao2025convergence,eshtehardian2026convergence,wang2026optimization,wang2026dp}. For two-layer KANs in regression, \cite{gao2025convergence} establishes convergence guarantees for full-batch GD and mini-batch  SGD under a positive-definiteness assumption on the expected NTK Gram matrix  with polynomial width requirements. The subsequent work \cite{eshtehardian2026convergence} considers full-batch GD with the second layer fixed and requires a width of order $\widetilde{\Omega}(n^2)$. For classification under NTK separability, the preliminary version \cite{wang2026optimization} obtains polylogarithmic width requirements and rates $\widetilde{\mathcal O}\big(1/(\gamma^2\eta T)\big)$ and $\widetilde{\mathcal O}\big(1/(\gamma^4n)\big)$ for the optimization and population risks of full-batch GD, respectively. 
The closest work on mini-batch training is \cite{wang2026dp}, which studies clipped and projected private mini-batch SGD. Its non-private specialization contains additional stochastic terms of orders $\widetilde{\mathcal O}\big(1/(\gamma\sqrt{BT})\big)$ and $\widetilde{\mathcal O}(\eta/B)$, and attains the fast population risk rate only under joint restrictions on the batch size, step size, and iteration numbers. In comparison, we analyze standard mini-batch SGD without clipping or projection, train both layers, and obtain the rates $\widetilde{\mathcal O}\big(1/(\gamma^2\eta T)\big)$ and $\widetilde{\mathcal O}\big(1/(\gamma^2n)\big)$ for every $B\in[n]$. Table~\ref{tab:comparison} summarizes these differences.

\medskip

\noindent\textit{Theoretical Analysis of Fully Connected Neural Networks.}
Most existing optimization and generalization results for neural networks concern fully connected architectures. A central tool is the NTK \cite{jacot2018neural}, which has enabled global convergence analyses and sharp statistical rates in the lazy-training regime \cite{arora2019fine,cao2019generalization,allen2019convergence,zou2020gradient,nguyen2024many,nitanda2021optimal,zhou2026optimal}, often under width requirements that scale polynomially with $n$. Generalization has also been studied using various techniques, including capacity-based arguments involving Rademacher complexity and covering numbers \cite{bartlett2017spectrally,frei2023random,ji2019polylogarithmic,nitanda2019gradient,lei2026optimization,zhou2026fine}. 
More recently, algorithmic stability has been used to derive algorithm dependent generalization bounds tied directly to the training dynamics \cite{richards2021stability,lei2022stability,taheri2024sharper,taheri2024generalization,wang2025generalization}. For shallow fully connected networks trained by GD, \cite{taheri2024generalization} combine self-bounded weak convexity, local quasi-convexity, and algorithmic stability to establish optimization and population risk guarantees under minimal width conditions. These ideas were subsequently extended to deep networks and more general gradient methods in \cite{taheri2024sharper}. More generally, algorithmic stability connects the sensitivity of a learning algorithm to replacing one training example with its expected generalization gap \cite{lei2020fine}. Our setting additionally requires controlling the stochastic mini-batch trajectory, coupling the randomized trajectories on neighboring datasets, and tracking how the batch size affects the admissible step size and computational complexity.

\medskip

\noindent\textbf{Organization.}
Section~\ref{sec:setup} introduces the learning problem, and Section~\ref{sec:main-results} presents our main results.
Section~\ref{sec:implications} discusses the computational implications, followed by numerical experiments in Section~\ref{sec:experiments}.
Section~\ref{proof} provides the proofs, and Section~\ref{sec:conclusion} concludes the paper.

\section{Learning problem and  Algorithms}\label{sec:setup}
In this section, we introduce the two-layer KAN model, formulate the learning problem, and present the mini-batch SGD algorithm used to train both layers.

\iffalse

\begin{wraptable}[18]{l}{0.49\columnwidth}
\vspace{-\baselineskip}
\centering
\caption{Main notation used throughout the paper.}
\label{tab:notation}
\scriptsize
\resizebox{\linewidth}{!}{
\begin{tabular}{ll}
\hline
Symbol & Meaning \\
\hline
$d$ & Input dimension \\
$m$ & Hidden width of the two-layer KAN \\
$p$ & Number of basis functions \\
$n$ & Number of training samples \\
$B$ & Mini-batch size \\
$T$ & Number of gradient iterations \\
$\eta$ & Step size \\
$\ba\in\R^{mdp}$ & First-layer parameters \\
$\bc\in\R^{mp}$ & Second-layer parameters \\
$\Theta=(\ba,\bc)$ & Full trainable parameter vector \\
$f_\Theta$ & Two-layer KAN predictor \\
$\mathcal{L}_S(\Theta)/\mathcal{L}(\Theta)$ & Empirical risk / population risk \\
$\mathcal{L}_{B_t}(\Theta)$ & Mini-batch empirical risk \\
$\|\cdot\|_2$ & Euclidean/spectral norm \\
\hline
\end{tabular}
}
\vspace{-\baselineskip}
\end{wraptable}
\fi

\subsection{Two-Layer Kolmogorov--Arnold Networks}
\label{subsec:model}

A Kolmogorov--Arnold network (KAN) is a feedforward neural network in which each edge is equipped with a learnable univariate function, typically parameterized by a finite-dimensional basis expansion. Following \cite{wang2026optimization}, we consider a two-layer KAN with input dimension $d$, hidden width $m$, and a scalar output. Each univariate edge function is parameterized using a basis $\{b_k\}_{k=1}^p$, and a bounded activation function $\sigma:\R\to\R$ is applied after the first layer. For an input $\bx=(x_1,\ldots,x_d)\in\R^d$, the network is defined as
\begin{equation}\label{eq:KAN}
f_{\Theta}(\bx) = \frac{1}{\sqrt{m}}\sum_{j=1}^m \sum_{k=1}^{p} c_{j,k}\, b_k\big(u_j(\bx)\big),
\end{equation}
where the hidden units take the form
\[
u_j(\bx) = \sigma\Big( \frac{1}{\sqrt{d}}\sum_{i=1}^d \sum_{k=1}^{p} a_{i,j,k}\, b_k(x_i) \Big),\qquad j\in[m].
\]
Here, we collect the trainable coefficients into two parameter vectors. For each hidden unit $j\in[m]$, the first-layer coefficients are arranged into $\ba_j=(a_{1,j,1},\ldots,a_{1,j,p},\ldots,a_{d,j,1},\ldots,a_{d,j,p})\in\R^{dp}$, and we write $\ba=(\ba_1,\ldots,\ba_m)\in\R^{mdp}$. Similarly, the second-layer coefficients $\{c_{j,k}\}_{k\in[p]}$ are collected into $\bc_j\in\R^p$, and we write $\bc=(\bc_1,\ldots,\bc_m)\in\R^{mp}$. The full trainable parameter is therefore $\Theta=(\ba,\bc)\in\R^{mp(d+1)}$.

\subsection{Learning Problem}\label{subsec:learningproblem}
We consider empirical risk minimization for the two-layer KAN classifier $f_{\Theta}$ defined in \eqref{eq:KAN}. Given an i.i.d.\ training sample $S=\{z_i=(\bx_i,y_i)\}_{i=1}^n$ drawn from a population distribution $\mathcal{P}$ over $\mathcal X\times\mathcal Y$, where $\mathcal X\subseteq\R^d$ denotes the input space and $\mathcal Y=\{-1,1\}$ the label set, we solve
\begin{equation}\label{eq:erm}
    \min_{\Theta\in\R^{mp(d+1)}}
    \mathcal{L}_S(\Theta)
    :=
    \frac{1}{n}\sum_{i=1}^n
    \ell\bigl(y_i f_\Theta(\bx_i)\bigr),
\end{equation}
where $\mathcal{L}_S(\Theta)$ denotes the empirical risk. The corresponding population risk is  
   $ \mathcal{L}(\Theta)
    :=
    \mathbb{E}_{(\bx,y)\sim\mathcal{P}}
    \bigl[\ell (y f_\Theta(\bx) )\bigr]$. 
We assume that $n\ge 2$, $\|\bx\|_2\le 1$ for $\bx \in \X$.
We use $\|\cdot\|_2$ to denote the Euclidean norm for vectors and the operator norm for matrices.
The loss function $\ell:\R\to\R_+$ is assumed to be nonnegative and convex.

To facilitate our analysis, we impose two standard assumptions following \cite{wang2026optimization,gao2025convergence,taheri2024sharper}.
The first controls the smoothness and boundedness of the activation function and the basis functions.
 
\begin{assumption}\label{ass:sigma}
Assume $\sigma$ satisfies $|\sigma(u)|\le B_\sigma$, $|\sigma'(u)|\le B'_\sigma$, and $|\sigma''(u)|\le B''_\sigma$ for all $u\in\R$.
Further, assume $\{b_k\}_{k=1}^p$ satisfy $|b_k(v)|\le B_b$, $|b_k'(v)|\le B'_b$, and $|b_k''(v)|\le B''_b$ for all $v\in [-1,+1] \cup \operatorname{range}(\sigma)$.
\end{assumption}

The second assumption imposes standard smoothness and self-boundedness conditions on the loss function.
\begin{assumption} \label{ass:loss}
    Assume the  nonnegative convex loss $\ell:\R \rightarrow \R_+$ satisfies
     $|\ell'(u)|\le B'_\ell,$ and $0\le \ell''(u) \le B''_\ell $ for all $u\in \R$. 
    Further, assume $\ell$ is self-bounded with $\alpha_\ell >0$, i.e., $|\ell'(u)|\le \alpha_\ell  \ell(u)$ for all $u\in\R$.
\end{assumption}
Assumption~\ref{ass:sigma} is satisfied, for example, by cubic or higher-degree B-splines together with bounded smooth activations such as the sigmoid and hyperbolic tangent. The logistic loss satisfies Assumption~\ref{ass:loss} with $B'_\ell=1$, $B''_\ell=1/4$, and $\alpha_\ell=1$; for simplicity, we use the upper bounds $B'_\ell=B''_\ell=\alpha_\ell=1$ unless otherwise stated. Throughout the paper, Assumptions~\ref{ass:sigma} and~\ref{ass:loss} are assumed to hold and are not restated in subsequent results, and $p$ is treated as a fixed constant, so that $B_b$, $B'_b$, $B''_b$ are also treated as constants.

\subsection{Mini-Batch SGD Algorithm}
\label{subsec:minibatch}

For a mini-batch $B_t\subseteq[n]$ with cardinality $|B_t|=B$, we define the corresponding mini-batch empirical risk as
$$\mathcal{L}_{B_t}(\Theta)
:=\frac{1}{B}
\sum_{i\in B_t}
\ell\bigl(y_i f_\Theta(\bx_i)\bigr).$$
Following \cite{gao2025convergence}, we initialize the two parameter blocks independently with standard Gaussian entries and train both layers using mini-batch SGD, as described in Algorithm~\ref{alg:minibatch-sgd}.

\begin{algorithm}[t]
\caption{Mini-Batch SGD for Two-Layer KANs}
\label{alg:minibatch-sgd}
\begin{algorithmic}[1]
\REQUIRE Training set $S=\{(\bx_i,y_i)\}_{i=1}^n$,
batch size $B\in[n]$, step size $\eta>0$, and number of iterations $T$.
\STATE Initialize
$\ba(0)\sim\mathcal{N}(0,\mathbf{I}_{mdp})$ and
$\bc(0)\sim\mathcal{N}(0,\mathbf{I}_{mp})$ independently.
\FOR{$t=0,1,\ldots,T-1$}
    \STATE Independently sample $B_t$ uniformly from all subsets of $[n]$
    with cardinality $B$.
    \STATE Set $\Theta(t)=(\ba(t),\bc(t))$.
    \STATE Compute
    $g_{\ba,t}
    =\partial_{\ba}\mathcal{L}_{B_t}(\Theta(t))$
    and
    $g_{\bc,t}
    =\partial_{\bc}\mathcal{L}_{B_t}(\Theta(t))$.
    \STATE Update
    $$
        \ba(t+1)
        =
        \ba(t)-\eta g_{\ba,t},
        \quad
        \bc(t+1)
        =
        \bc(t)-\eta g_{\bc,t}.
    $$
\ENDFOR
\STATE \textbf{return} $\Theta(T)=(\ba(T),\bc(T))$.
\end{algorithmic}
\end{algorithm}

The batch size $B$ continuously interpolates between stochastic and full-batch gradient methods: $B=1$ corresponds to standard SGD, whereas $B=n$ recovers full-batch GD.
A central goal of this paper is to understand the role of the batch size in KAN training, in particular how it affects the admissible step size and computational complexity while preserving the same leading-order optimization and population risk rates.

\section{Main Results}\label{sec:main-results}

\subsection{Optimization Guarantees of Mini-batch SGD}\label{subsec:opt}
In this subsection, we establish high-probability optimization guarantees for mini-batch gradient-based methods across the full range of batch sizes, including full-batch GD and SGD as special cases. 
We first introduce several quantities that capture the effect of mini-batch
sampling. Define
\[ q_B = \frac{n-B}{B(n-1)} \quad \text{and} \quad r_B = \min\Big\{ 1,\frac{n-B}{B} \Big\}, \]
where $q_B$ governs the conditional variance induced by mini-batch sampling, and $r_B$ controls the magnitude of the corresponding fluctuations. Notice that $q_n=r_n=0$. Moreover, if $B\le(1-c)n$ for some fixed constant $c\in(0,1)$, then $q_B\asymp B^{-1}$.

Let $\Theta^*\in\R^{mp(d+1)}$ be a reference point satisfying $\|\Theta(0)-\Theta^*\|_2\ge1$. Define $\Lambda_{\Theta^*}=\|\Theta(0)-\Theta^*\|_2$ and
\[ \mathfrak{C}_S(\Theta^*)=2\eta T\mathcal{L}_S(\Theta^*)+\Lambda_{\Theta^*}^2. \] 
For $\delta\in(0,1)$, define $G_0 = C_{\sigma,b}\,p \big( \sqrt p+ \sqrt{ {\log(16/\delta)}/{m}}+ 1 \big)$ and  $H_{\Lambda_{\Theta^*}} = \ell(0) + B'_{\ell}\big(C_{\sigma,b}p\sqrt{\log(16/\delta)} + 3G_0\Lambda_{\Theta^*}\big)$,  where $C_{\sigma,b}$ is a constant depending on $\sigma$ and $b$.  
We further define
\[ \Phi_{\mathrm{loss}}(\Theta^*)  = \frac4T \log \big(\frac{16T}{\delta} \big)(q_B+r_B)H_{\Lambda_{\Theta^*}}  
\quad \text{ and } \quad 
 \Phi_{\mathrm{samp}}(\Theta^*) = \frac{32}{T} \log \big(\frac{16T}{\delta} \big)
\left( q_B G_0^2 \Lambda_{\Theta^*}^2 + r_B G_0 \Lambda_{\Theta^*}
+ \eta r_B^2 G_0^2 \right). \]
The term $\Phi_{\mathrm{samp}}(\Theta^*)$ quantifies the stochastic error arising from the mini-batch gradient, while $\Phi_{\mathrm{loss}}(\Theta^*)$ is used to control the stochastic trajectory localization.

We are now ready to state the high-probability optimization guarantee. The reference point $\Theta^*\in\R^{mp(d+1)}$ may depend on $S$ and the initialization $\Theta(0)$, but is independent of the mini-batch sampling. Hence the assumptions of Theorem~\ref{thm:opt-error} may themselves be random, and its probability guarantee means that the probability of these assumptions holding while the conclusions fail is at most $\delta$. Here we suppress the dependence on $p$.
\begin{theorem}[Optimization -- General bound]\label{thm:opt-error}
Let $\delta\in(0,1)$, $T\ge1$, $B\in[n]$, and let $\Theta^*\in\R^{mp(d+1)}$ satisfy $\|\Theta(0)-\Theta^*\|_2\ge1$.
Assume $\eta \le {1}/{(32G_0^2)}$ and $\eta T \left( \mathcal{L}_S(\Theta^*) + \Phi_{\mathrm{samp}}(\Theta^*) \right) \le  \Lambda_{\Theta^*}^2/4$. 
Further, assume \footnote{We denote $A\lesssim B$ if there exists a universal constant $c>0$ such that $A\leq cB$, $A\gtrsim B$ if there exists a universal constant $c>0$ such that $A\geq cB$.
We denote $A\asymp B$ if $A\lesssim B$ and $B\lesssim A$.}
\begin{align}\label{eq:con-m-1}
m  \gtrsim  \max \big\{&pd,   \log ( {m}/{\delta}),  
 \Lambda_{\Theta^*}^4 \big( \sqrt{\log ( { m}/{\delta} )} +  \Lambda_{\Theta^*} \big)^2,   \big( \Lambda_{\Theta^*}^2 + \eta T \left( \mathcal{L}_S(\Theta^*) +\Phi_{\mathrm{samp}}(\Theta^*) + \Phi_{\mathrm{loss}}(\Theta^*) \right) \big)^2
\big\}.
\end{align}
Then, with probability at least $1-\delta$ over the randomness of
the initialization and the mini-batch sampling, for every
$t=0,\ldots,T$, 
\[\max_{j\in[m]} \|\bc_j(t)-\bc_j(0)\|_2 \le 1, \quad  \|\Theta(t)-\Theta^*\|_2 \le \sqrt{2}\Lambda_{\Theta^*} 
\quad \text{and} \quad
\|\Theta(t)-\Theta(0)\|_2 \le 3\Lambda_{\Theta^*}. \] 
Moreover,
\[ \frac1T \sum_{t=0}^{T-1} \mathcal{L}_S(\Theta(t))
=\O\Big( \frac{\mathfrak{C}_S(\Theta^*)}{\eta T}\Big). \]
\end{theorem}
Theorem~\ref{thm:opt-error} provides an oracle-type bound for a reference point $\Theta^*$ satisfying its conditions. Since $\mathfrak C_S(\Theta^*)=2\eta T\mathcal L_S(\Theta^*)+\Lambda_{\Theta^*}^2$, it states that
\[
\frac1T\sum_{t=0}^{T-1}\mathcal L_S(\Theta(t))\lesssim \mathcal L_S(\Theta^*)+\frac{\|\Theta^*-\Theta(0)\|_2^2}{\eta T}.
\]
Moreover, the condition $\eta T\mathcal L_S(\Theta^*)\le\Lambda_{\Theta^*}^2/4$ ensures that the first term is at most of the order of the second, so that the bound is of order $\Lambda_{\Theta^*}^2/(\eta T)$. Consequently, a fast optimization rate follows whenever there exists a reference point satisfying these conditions that remains close to $\Theta(0)$. Theorem~\ref{thm:opt-ntk} below shows that such a reference point exists under NTK separability. The batch size does not enter this bound directly, but only through $\Phi_{\mathrm{samp}}$ and $\Phi_{\mathrm{loss}}$ in the conditions of the theorem. In addition, Theorem~\ref{thm:opt-error} shows that the mini-batch SGD iterates remain in a controlled neighborhood of both the initialization $\Theta(0)$ and the reference point $\Theta^*$.

The main difficulty compared with the full-batch GD analysis in \cite{wang2026optimization} is that the mini-batch gradient introduces stochastic fluctuations that are correlated with the optimization trajectory. In the one-step potential recursion, these fluctuations give rise to both a martingale term and a quadratic fluctuation term, which must be controlled uniformly over the trajectory while ensuring that the iterates remain in the region where the local smoothness and almost-convexity of the loss hold. We explain the key idea for controlling the martingale term in the following remark, and give the detailed proofs in Section~\ref{subsec:proof-opt}.
\begin{remark}[Self-boundedness and improved stochastic rates]
The central quantity in the proof of Theorem~\ref{thm:opt-error} is the accumulated martingale-difference fluctuation
\[ \sum_{t=0}^{T-1} \left\langle \nabla\mathcal L_{B_t}(\Theta(t))
- \nabla\mathcal L_S(\Theta(t)), \Theta(t)-\Theta^* \right\rangle. \]
A direct application of an Azuma--Hoeffding-type inequality, which only uses a uniform bound on the martingale increments, would typically yield an $\widetilde{\mathcal O}(\sqrt T)$ bound for this term and hence an $\widetilde{\mathcal O}(1/\sqrt T)$ contribution after normalization by $T$.

The key idea for improving this rate is to exploit the self-boundedness of the loss. On the localization event used in that proof, this yields the loss-dependent conditional variance bound $\E\big[ \langle \nabla\mathcal L_{B_t}(\Theta(t)) - \nabla\mathcal L_S(\Theta(t)), \Theta(t)-\Theta^* \rangle^2 \, |\, \mathcal F_t\big]
\lesssim q_B G_0^2 \Lambda_{\Theta^*}^2 \mathcal L_S(\Theta(t))$, where $\mathcal F_t$ denotes the history up to iteration $t$ before drawing the mini-batch $B_t$.
Applying Freedman's inequality then bounds the accumulated fluctuation by an absorbable fraction of the cumulative empirical risk plus a logarithmic residual, thereby avoiding the $\sqrt T$ accumulation and yielding the $\widetilde{\mathcal O}(1/T)$-type stochastic contribution.
\end{remark}

To obtain an explicit optimization rate from Theorem~\ref{thm:opt-error}, we impose a separability condition on the NTK features at initialization.
As shown in \cite{nitanda2019gradient}, this condition is weaker than the positive-definiteness assumption on the NTK Gram matrix commonly used in the literature \cite{arora2019fine,du2019gradient,gao2025convergence}.
Its empirical plausibility for two-layer KANs on several nonlinear classification tasks was examined in our preliminary work \cite{wang2026optimization}. 
\begin{assumption}[NTK separability]\label{ass:ntk}
Let $\gamma\in(0,1]$.
For a given initialization $\Theta(0)$, assume that, for
$\mathcal P^n$-almost every training set
$S=\{(\bx_i,y_i)\}_{i=1}^n$, there exists a unit vector
$\Theta_0=\Theta_0(S,\Theta(0))\in\R^{mp(d+1)}$ such that
\[
y_i\big\langle \nabla f_{\Theta(0)}(\bx_i),\Theta_0\big\rangle
\ge \gamma,
\qquad \forall i\in[n].
\]
\end{assumption} 
\begin{remark}\label{rem:ntk}
Assumption~\ref{ass:ntk} allows the separating direction $\Theta_0$ to depend on both $S$ and $\Theta(0)$, while the margin $\gamma$ is common to almost all training sets.
For a given initialization satisfying this assumption, the separability condition holds simultaneously for $S$ and for all the neighboring datasets used in our stability analysis in Section~\ref{sec:appe-gen}, almost surely over the draws involved. All subsequent results concern initializations for which Assumption~\ref{ass:ntk} holds. The stated probability $1-\delta$ refers to the remaining initialization events and, where applicable, to the mini-batch sampling.

\end{remark}

For concreteness, we specialize to the logistic loss in the following theorem, which shows that with network width polylogarithmic in $T$ and $n$, mini-batch SGD with any batch size $B$ can attain a $\widetilde{\O}(1/\gamma^2 \eta T)$ optimization rate. Here and below we suppress the dependence on $p$ and on logarithmic factors in the width condition and in the stated rate. 
\begin{theorem}[Optimization under NTK separability]\label{thm:opt-ntk}
Suppose Assumption~\ref{ass:ntk} holds and let $\ell$ be the logistic loss.  Let $T\ge 2$ and $\tau_T = \frac{2}{\gamma}\big(C_{\sigma,b}p\sqrt{\log(16/\delta)} + \log(T)\big)$. 
Assume $\eta \le \frac{1}{32 G_0^2}$  and  $\frac{\eta}{\tau_T^2} + 32\eta\log \big(\frac{16T}{\delta} \big) \big( q_BG_0^2 +\frac{r_BG_0}{\tau_T} +\frac{\eta r_B^2G_0^2}{\tau_T^2} \big) \le \frac14$. 
Further, assume $m\gtrsim\max\bigl\{pd,\;\gamma^{-6}\log(m/\delta)\bigl(\log^6(T)+\log^3(n/\delta)\bigr)\bigr\}$.  
Then, with probability at least $1-\delta$ over the randomness of
the initialization and the mini-batch sampling,
\[ \frac1T\sum_{t=0}^{T-1}\mathcal L_S(\Theta(t))
=\widetilde{\O}\Big( \frac{1}{\gamma^2\eta T}   \Big). \]
\end{theorem}
Theorem~\ref{thm:opt-ntk} shows that every batch size $B\in[n]$ attains the same rate $\widetilde{\mathcal O}(1/(\gamma^2\eta T))$. In particular, the stochastic error induced by mini-batch sampling does not appear as an additional term in the bound. The width condition is also uniform over $B$. Although the exact width condition inherited from Theorem~\ref{thm:opt-error} depends on $B$ through $\Phi_{\mathrm{samp}}$ and $\Phi_{\mathrm{loss}}$, this dependence is dominated by the $\widetilde{\mathcal O}(\gamma^{-6}\,\mathrm{polylog}(m/\delta,T,n/\delta))$ width required to control the network curvature under NTK separability. 
The batch size therefore enters only through the step-size condition, via $q_B$ and $r_B$, and determines how large $\eta$ can be chosen. This dependence is made explicit in Section~\ref{subsec:batch-step}.

\smallskip

As two special cases of Theorem~\ref{thm:opt-ntk}, we consider the
extreme batch sizes $B=n$ and $B=1$, corresponding to full-batch GD
and standard SGD, respectively.

\begin{corollary}\label{cor:opt-ntk-extreme}
Suppose Assumption~\ref{ass:ntk} holds and let $\ell$ be the logistic loss. Let $T\ge 2$. Assume $m \gtrsim \max \{pd, \gamma^{-6} \log(m/\delta) \big( \log^6(T)+\log^3(n/\delta) \big)\}.$   
Then the following statements hold. 
\begin{enumerate}[label=(\alph*), leftmargin=1.7em]
\item \textbf{Full-batch GD.} Let $B=n$ and   $\eta\lesssim 1 $ be a sufficiently small constant.
With probability at least $1-\delta$ over the initialization, 
\[\mathcal L_S(\Theta(T))
\le \frac1T\sum_{t=0}^{T-1}\mathcal L_S(\Theta(t))
=\widetilde{\O}\Big( \frac{1}{\gamma^2\eta T}\Big).\]

\item \textbf{SGD.} Let $B=1$ and assume $\eta\le\frac{1}{32G_0^2}$ 
and $\frac{\eta}{\tau_T^2} + 32\eta\log \big(\frac{16T}{\delta} \big) \big( G_0^2+\frac{G_0}{\tau_T}
+\frac{\eta G_0^2}{\tau_T^2} \big) \le\frac14$. 
Then, with probability at least $1-\delta$ over the randomness of
the initialization and the mini-batch sampling, 
\[\frac1T\sum_{t=0}^{T-1}\mathcal L_S(\Theta(t))
=\widetilde{\O}\Big( \frac{1}{\gamma^2\eta T}\Big).\] 
\end{enumerate}
\end{corollary}
Part (a) in the above corollary recovers both the conditions on $m$ and $\eta$ and the convergence rate $\widetilde{\mathcal O}(1/(\gamma^2\eta T))$ established in \cite{wang2026optimization}.  
%Here, $\eta\lesssim1$ denotes a sufficiently small constant step size, with an explicit sufficient condition given in the proof.
Part~(b) shows that SGD retains the same rate as full-batch GD.
Indeed, under the stated width condition, $G_0=\mathcal O(1)$ for fixed $p$, and the choice $\eta\asymp1/\log(16T/\delta)$ is admissible.
The main differences are that SGD requires a more restrictive step size and provides a guarantee for the trajectory-averaged risk rather than the final iterate, while using only one sample per iteration.

\

\noindent\textbf{Comparison.}
The work most closely related to our analysis is \cite{wang2026dp}, which studies clipped and projected private mini-batch SGD for two-layer KANs with the second layer fixed at initialization. 
Setting the noise level to zero, their analysis specializes to non-private mini-batch SGD and gives an optimization bound of order $A_{\mathrm{non}}:=\widetilde{\O}\big(\frac{1}{\gamma^2\eta T}+\frac{1}{\gamma\sqrt{BT}}+\frac{\eta}{B}\big)$, in which the term $ {\eta}/{B}$ does not decay with $T$ and the term $ {1}/{(\gamma\sqrt{BT})}$ decays only as $ {1}/{\sqrt T}$. 
The rate $\widetilde{\O}( {1}/{(\gamma^2\eta T)})$ is therefore recovered only when $B$ and $\eta$ are chosen jointly with $T$. 
Our bound consists of the single term $\widetilde{\O}( {1}/{(\gamma^2\eta T)})$ and is attained for every $B\in[n]$. 
Both analyses are carried out under NTK separability and require a width that is only polylogarithmic in $n$, but we analyze standard mini-batch SGD without clipping or projection and train both layers rather than keeping the second layer fixed. Detailed comparison is given in Table~\ref{tab:comparison}. 

The works \cite{gao2025convergence} and \cite{eshtehardian2026convergence} also provide an optimization analysis for two-layer KANs, but focus on regression under a positive-definiteness assumption on the expected NTK Gram matrix $G^\infty$, i.e., $\lambda_{\min}(G^\infty)>0$.
In particular, \cite{gao2025convergence} establishes global linear convergence for full-batch GD and, for mini-batch SGD, linear convergence in expectation on a high-probability event, with a width requirement polynomial in $n$.
A subsequent work \cite{eshtehardian2026convergence} trains only the first layer and keeps the second layer fixed, and establishes convergence for full-batch GD with a width requirement of $m=\widetilde\Omega(n^2)$.

\subsection{Generalization Guarantees of Mini-batch SGD}\label{subsec:gen-gd}
To derive population risk guarantees for mini-batch SGD, we use the following error decomposition
\[ \frac1T\sum_{t=0}^{T-1}
\E_{S,\mathcal B}\big[\mathcal L(\Theta(t))\big]  =\frac1T\sum_{t=0}^{T-1} \E_{S,\mathcal B}
\big[ \mathcal L(\Theta(t))  - \mathcal L_S(\Theta(t)) \big] + \frac1T\sum_{t=0}^{T-1} \E_{S,\mathcal B} [\mathcal L_S(\Theta(t))]. \]
Here, $\mathcal B=(B_0,\ldots,B_{T-1})$ denotes the sequence of mini-batches, and the expectation is taken with respect to the training sample $S$ and $\mathcal B$ for a fixed initialization $\Theta(0)$. 
The first term is the generalization gap along the training trajectory, which we control by an algorithmic stability analysis. 
We then combine it with the optimization guarantee established in Theorem~\ref{thm:opt-error} to obtain a bound on the averaged population risk. More details can be found in Section~\ref{sec:appe-gen}. 
We state the guarantee for the trajectory-averaged risk rather than for the last iterate, since Theorem~\ref{thm:opt-error} controls the averaged empirical risk $\frac1T\sum_{t=0}^{T-1}\mathcal L_S(\Theta(t))$, and for $B<n$ the empirical risk is not monotone along the trajectory. 
For $B=n$ the empirical risk is non-increasing, and the corresponding last-iterate guarantee is given in Corollary~\ref{cor:population-ntk-extreme}.

We define $\mathfrak C(\Theta^*) := \E_S\big[\mathfrak C_S(\Theta^*)\big]$. 
Let 
\[ \varepsilon_0 := \min\Big\{1,\big[\eta T\big(1+\ell(0)+\sqrt{mp}+\eta T\big)\big]^{-1}\Big\} \qquad\text{and}\qquad \rho := \frac{\delta\varepsilon_0}{4}. \]
Here, $G_0$, $H_{\Lambda_{\Theta^*}}$, $\Phi_{\mathrm{samp}}$ and $\Phi_{\mathrm{loss}}$ are evaluated with the internal failure probability $\rho$ rather than $\delta$, and we denote $c_{\mathrm{stab}} = C_{\sigma,b}\, p^{3/2}\big(\sqrt p + \sqrt{\log(8m/\rho)} + 1\big)$. 
Since $\varepsilon_0$ depends on $m$ only through $\sqrt{mp}$, the resulting width condition remains an implicit condition on $m$ of the same form as in Theorem~\ref{thm:opt-error}. 
Below we present the general bound of the population risk.

\begin{theorem}[Population risk -- General bound]\label{thm:population-risk}
Let $\delta\in(0,1)$. Assume $\eta T\gtrsim n$ and $\eta\le\frac{1}{32G_0^2}$. Further, assume that for almost all draws of $S$, the reference point $\Theta^*$ satisfies both $4\eta T\big(\mathcal L_S(\Theta^*)+\Phi_{\mathrm{samp}}(\Theta^*)\big)\le\Lambda_{\Theta^*}^2$ and
\begin{align*}
m\gtrsim \max\Big\{& pd + \log(m/\rho), \ p^3\Lambda_{\Theta^*}^4
\big( \sqrt p+ \sqrt{\log(m/\rho)} + \Lambda_{\Theta^*} \big)^2,  c_{\mathrm{stab}}^2 \big( \Lambda_{\Theta^*}^2 +\eta T\big( \mathcal L_S(\Theta^*) +\Phi_{\mathrm{samp}}(\Theta^*) +\Phi_{\mathrm{loss}}(\Theta^*) \big) \big)^2 \Big\}.
\end{align*}
Then, with probability at least $1-\delta$ over the initialization,
\begin{align*}
\frac1T\sum_{t=0}^{T-1}\E_{S,\mathcal B}\big[\mathcal L(\Theta(t))\big] = \O\Big(\frac{\mathfrak C(\Theta^*)}{n}\Big).
\end{align*}
\end{theorem}

We instantiate Theorem~\ref{thm:population-risk} under NTK separability, where a  fast rate in $n$ up to logarithmic factors is obtained.
\begin{theorem}[Population risk under NTK separability] \label{thm:population-ntk}
Suppose Assumption~\ref{ass:ntk} holds and let $\ell$ be the logistic
loss. Let $T\ge2$ and $\tau_T = \frac{2}{\gamma}\big(C_{\sigma,b}p\sqrt{\log(16/\rho)} + \log(T)\big).$ 
Assume $\eta T\gtrsim n$, $\eta\le \frac{1}{32G_0^2}$, and $\frac{\eta}{\tau_T^2} + 32\eta\log \big(\frac{16T}{\rho} \big) \big( q_BG_0^2 +\frac{r_BG_0}{\tau_T} +\frac{\eta r_B^2G_0^2}{\tau_T^2} \big) \le \frac14$. 
Further, assume $m\gtrsim \max\big\{pd, \ \gamma^{-6}\log(m/\rho) \big( \log^6(T)+\log^3(n/\rho) \big)\big\}$. 
Then, with probability at least $1-\delta$ over the initialization,
\[ \frac1T\sum_{t=0}^{T-1} \E_{S,\mathcal B} \big[ \mathcal L(\Theta(t)) \big]
= \widetilde{\O} \Big( \frac{1 }{\gamma^2 n} \Big) . \]
\end{theorem}
Theorem~\ref{thm:population-ntk} shows that the same conclusion holds at the population level: every batch size $B\in[n]$ attains the rate $\widetilde{\mathcal O}(1/(\gamma^2 n))$, and the batch size enters only through the admissible step-size condition. 
The two extreme cases $B=n$ and $B=1$, corresponding to full-batch GD and standard SGD, are summarized in the following corollary.
\begin{corollary}\label{cor:population-ntk-extreme}
Suppose Assumption~\ref{ass:ntk} holds. Let $\ell$ be the logistic loss and $T\ge2$. Assume $m\gtrsim \max \big\{pd, \ \gamma^{-6}\log(m/\rho)\big(\log^6(T)+\log^3(n/\rho)\big)\big\}$ and $\eta T\gtrsim n$.  
\begin{enumerate}[label=(\alph*), leftmargin=1.7em]
\item \textbf{Full-batch GD.}
Let $B=n$ and let $\eta\lesssim1$ be a sufficiently small constant.
Then, with probability at least $1-\delta$ over the initialization,
\[ \E_S\big[\mathcal L(\Theta(T))\big] =\widetilde{\O}\Big( \frac{1}{\gamma^2 n}\Big). \]

\item \textbf{SGD.}
Let $B=1$ and assume $\eta\le\frac{1}{32G_0^2}$ 
and $\frac{\eta}{\tau_T^2} + 32\eta\log \big(\frac{16T}{\rho} \big) \big( G_0^2+\frac{G_0}{\tau_T} +\frac{\eta G_0^2}{\tau_T^2} \big) \le\frac14$. 
Then, with probability at least $1-\delta$ over the initialization,
\[ \frac1T\sum_{t=0}^{T-1} \E_{S,\mathcal B}\big[\mathcal L(\Theta(t))\big]  =\widetilde{\O}\Big( \frac{1}{\gamma^2 n}\Big). \]
\end{enumerate}
\end{corollary} 
Part~(a) provides a guarantee for the last iterate, whereas part~(b) controls only the trajectory-averaged population risk.  In both cases, choosing an admissible step size with $\eta T\asymp n$ allows $T=\widetilde{\mathcal O}(n)$. Consequently, the population risk rate $\widetilde{\mathcal O}(1/(\gamma^2 n))$ can be achieved with a network width that is polylogarithmic in $n$. 

\begin{remark}[Improved dependence on the NTK margin]
Our result improves the dependence of the population risk rate for GD from $\widetilde{\mathcal O}(1/(\gamma^{4}n))$ in \cite{wang2026optimization} to $\widetilde{\mathcal O}(1/(\gamma^{2}n))$.
This improvement originates from the sharper stability bound established in Lemma~\ref{lem:stability} in Section~\ref{sec:appe-gen}. In \cite{wang2026optimization}, the trajectory of GD was controlled through the global estimate $\|\Theta(t)-\Theta(0)\|_2 \lesssim \Lambda_{\Theta^*}$, 
which gives $\max_{j\in[m]} \|\bc_j(t)-\bc_j(0)\|_2 \lesssim \Lambda_{\Theta^*}$. 
Substituting this estimate into $\|\nabla f_{\Theta(t)}(\bx)\|_2$ introduces a dependence on $\Lambda_{\Theta^*}$, and since the gradient bound enters twice in the stability argument, this leads to an additional $\Lambda_{\Theta^*}^2$ factor. In contrast, our refined trajectory analysis directly establishes $\max_{j\in[m]} \|\bc_j(t)-\bc_j(0)\|_2 \le 1$, 
and hence yields a gradient bound independent of $\Lambda_{\Theta^*}$. Consequently, the stability bound improves from a quantity of order $\frac{\eta\Lambda_{\Theta^*}^2}{n} \sum_{t=0}^{T-1}\mathcal L_S(\Theta(t))$  to $\frac{\eta}{n} \sum_{t=0}^{T-1}\mathcal L_S(\Theta(t))$,  thereby removing the additional $\Lambda_{\Theta^*}^2$ factor from the general population risk bound in Theorem~\ref{thm:population-risk}. 
Since $\Lambda_{\Theta^*}=\widetilde{\mathcal O}(1/\gamma )$ under NTK separability, this yields the improved $\widetilde{\mathcal O}(1/(\gamma^{2}n))$ dependence.
\end{remark}

\

\noindent\textbf{Comparison.} 
Most existing generalization results for KANs are \emph{algorithm-independent} \cite{zhang2025generalization,li2025generalization,liu2025rate}. 
The closest to ours is \cite{wang2026dp}, which studies private mini-batch SGD for two-layer KANs and whose population risk analysis is also based on algorithmic stability. 
In the non-private case and with a width polylogarithmic in $n$, their bound is of order $\widetilde{\O}\big( (1+\frac{\eta T}{n})A_{\mathrm{non}} + \sqrt m\delta \big)$, where $A_{\mathrm{non}}$ denotes their optimization bound discussed in Section~\ref{subsec:opt}. 
The rate $\widetilde{\O}( {1}/{(\gamma^2 n)})$ is obtained there only in the representative regime $B\lesssim\gamma\sqrt n$, $\eta\asymp \frac{B}{n}$ and $T\asymp \frac{n^2}{\gamma^2 B}$, so that the batch size is restricted to $B\lesssim \gamma\sqrt n $ and both $\eta$ and $T$ must be chosen jointly with $B$ and $n$. 
In contrast, Theorem~\ref{thm:population-ntk} attains $\widetilde{\O}( {1}/{(\gamma^2 n)})$ for every $B\in[n]$, requiring only $\eta T\gtrsim n$ in addition to the step-size condition. 
Moreover, their separability condition is assumed to hold with high probability conditional on the initialization, whereas Assumption~\ref{ass:ntk} is stated almost surely and therefore transfers directly to the neighboring datasets. 
For full-batch GD, Corollary~\ref{cor:population-ntk-extreme} improves the rate $\widetilde{\O}( {1}/{(\gamma^4 n)})$ of \cite{wang2026optimization} to $\widetilde{\O}( {1}/{(\gamma^2 n)})$. 
A detailed comparison is given in Table~\ref{tab:comparison}.

\section{Computational Implications}\label{sec:implications}
In this section, we discuss the computational implications of our theoretical results, focusing on how the batch size affects the admissible step size, iteration complexity, and sample gradient complexity. In Section~\ref{sec:experiments}, we investigate whether these predicted trends are observed in practice.

\subsection{Batch Size and Admissible Step Size}\label{subsec:batch-step}
 
We examine how the batch size $B$ affects the admissible step size $\eta$ in Theorem~\ref{thm:opt-ntk}. Theorem~\ref{thm:population-ntk} inherits the same step-size condition, with the failure probability replaced by the internal parameter $\rho$.   
The relevant step-size conditions in Theorem~\ref{thm:opt-ntk} are 
\begin{equation}\label{eq:batch-stepsize}
\eta\le\frac{1}{32G_0^2}
\quad\text{and}\quad
\frac{\eta}{\tau_T^2}
+32\eta \log(16T/\delta)
\Big(
q_BG_0^2+\frac{r_BG_0}{\tau_T}
+\frac{\eta r_B^2G_0^2}{\tau_T^2}
\Big)
\le\frac14.
\end{equation}
Note that both $q_B$ and $r_B$ are non-increasing in $B$.
Therefore, for fixed $T$, $n$ and the remaining parameters, increasing $B$ relaxes the stochastic terms in \eqref{eq:batch-stepsize}, allowing a potentially larger step size $\eta$.
However, the admissible $\eta$ cannot increase indefinitely.
The smoothness restriction $\eta\le1/(32G_0^2)$ and the term $\eta/\tau_T^2$ are independent of $B$.
%In particular, when $B=n$, we have $q_B=r_B=0$, and \eqref{eq:batch-stepsize} reduces to $\eta\le1/(32G_0^2)$ and $\eta/\tau_T^2\le1/4$.
Thus, increasing the batch size relaxes the stochastic step-size restrictions, but the improvement is ultimately limited by the batch-size-independent constraints.

To make this dependence more explicit, suppose that  $m$ is sufficiently large, so that $G_0\asymp1$. We focus on the regime $\tau_T\gtrsim\log(16T/\delta)$, which covers the typical setting where $p$ and $\gamma$ are fixed and $\log(1/\delta)\lesssim\log (T)$. Indeed, in this case, the definition of $\tau_T$ implies $\tau_T\gtrsim\log (T) \asymp\log(16T/\delta)$. Let $\eta_{\max}(B)$ denote the largest step size satisfying \eqref{eq:batch-stepsize}.
We consider separately the following two cases.

\bigskip

\noindent\textit{Case 1:}  If $B\le n/2$, 
then $q_B\asymp1/B$ and $r_B=1$.
Therefore, the step-size conditions in \eqref{eq:batch-stepsize} reduce to
\begin{equation*} 
\eta_{\max}(B)
\asymp
\min\Big\{1,\frac{B}{\log(16T/\delta)} \Big\} 
\qquad \text{for} \qquad B\le\frac n2.
\end{equation*}
Thus, $\eta_{\max}(B)\asymp B/\log(16T/\delta)$ when $B\lesssim \log(16T/\delta)$, whereas it reaches a constant order when $\log(16T/\delta)\lesssim B\le n/2$.

\bigskip

\noindent\textit{Case 2: } If $n/2<B\le n$, 
then  $r_B=\frac{n-B}{B}$ and $q_B=\frac{r_B}{n-1}$. 
Eq.\eqref{eq:batch-stepsize} reduces to  $\eta_{\max}(B)
\asymp
\min\big\{
1,
\frac{n-1}{\log(16T/\delta)r_B},
\frac{\tau_T}{\log(16T/\delta)r_B}
\big\}$ for $B<n$. 
At $B=n$, we have $r_B=0$, and hence $\eta_{\max}(n)\asymp1$.
When $n\gtrsim\log(16T/\delta)$, both $(n-1)/(\log(16T/\delta)r_B)$ and $\tau_T/(\log(16T/\delta)r_B)$ are at least of constant order throughout this range.
It follows that
\[
\eta_{\max}(B)\asymp1 
\qquad \text{for} \qquad  \frac n2<B\le n.
\]

\medskip

Combining the above two cases, when $\tau_T\gtrsim \log(16T/\delta)$ and $n\gtrsim\log(16T/\delta)$, we obtain
\begin{equation}\label{eq:eta-batch-scaling}
\eta_{\max}(B)
\asymp
\min\Big\{\frac{B}{\log(16T/\delta)},1\Big\} 
\qquad \text{for} \qquad  1\le B\le n.
\end{equation}
Thus, in the small-batch regime $B\lesssim \log(16T/\delta)$, increasing $B$ permits a proportionally larger step size.
In the large-batch regime $B\gtrsim \log(16T/\delta)$, the admissible step size has already reached a constant order, and further increasing $B$ does not improve its order.
The transition therefore occurs at the critical batch size $B^*\asymp \log(16T/\delta)$.

\subsection{Batch Size and Computational Cost}\label{subsec:batch-cost}

We next examine how the batch size affects the computational cost.
Let $T_\epsilon(B)$ denote the minimum number of iterations required to reach an empirical risk at most $\epsilon$, and let $N_\epsilon(B)=BT_\epsilon(B)$ denote the corresponding sample-gradient complexity, i.e., the total number of individual-example gradient evaluations.
We discuss the resulting iteration and sample-gradient complexities separately for optimization and population risk.

\medskip

\noindent\textit{Optimization cost.}
Theorem~\ref{thm:opt-ntk} guarantees $\min_{0\le t<T}\mathcal L_S(\Theta(t)) \le \frac1T\sum_{t=0}^{T-1}\mathcal L_S(\Theta(t)) =\widetilde{\mathcal O}\big( {1}/{(\gamma^2\eta T)}\big)$. 
Therefore, a sufficient iteration budget for reaching empirical risk $\epsilon$ is of order $1/(\gamma^2\eta\epsilon)$.
Under the regime considered in Section~\ref{subsec:batch-step}, substituting \eqref{eq:eta-batch-scaling} gives
\begin{align*}
T_\epsilon^{\mathrm{suff}}(B)
&=\widetilde{\mathcal O}\Big(
\frac{1}{\gamma^2\epsilon}
\max\Big\{\frac{\log(16T/\delta)}{B},1\Big\}
\Big),\qquad 
N_\epsilon^{\mathrm{suff}}(B)=\widetilde{\mathcal O}\Big(
\frac{1}{\gamma^2\epsilon}
\max\big\{\log(16T/\delta),B\big\}
\Big).
\end{align*} 
Thus, for $B\lesssim B^*$, increasing $B$ reduces $T_\epsilon^{\mathrm{suff}}(B)$ approximately as $1/B$ without changing the order of $N_\epsilon^{\mathrm{suff}}(B)$.
For $B\gtrsim B^*$, $T_\epsilon^{\mathrm{suff}}(B)$ saturates, whereas $N_\epsilon^{\mathrm{suff}}(B)$ increases approximately linearly with $B$.
Consequently, batch sizes near $B^*$ offer a favorable trade-off between iteration and sample-gradient complexities. 
These trends are also supported by the experimental results in Section~\ref{sec:experiments}.

\medskip

\noindent\textit{Population risk cost.}
Theorem~\ref{thm:population-ntk} establishes the fast population risk rate $\widetilde{\mathcal O}\big({1}/{(\gamma^2n)}\big)$  under the additional condition $\eta T\gtrsim n$ and the same batch-size-dependent step-size condition, with $\delta$ replaced by $\rho$.
Consequently, the corresponding sufficient computational budgets satisfy
\[
T_{\mathrm{pop}}^{\mathrm{suff}}(B)
=\widetilde{\mathcal O}\Big(
n\max\Big\{\frac{\log(16T/\rho)}{B},1\Big\}
\Big),
\qquad
N_{\mathrm{pop}}^{\mathrm{suff}}(B)
=\widetilde{\mathcal O}\Big(
n\max\big\{\log(16T/\rho),B\big\}
\Big).
\]
Hence, increasing the batch size up to the critical batch size $B^*$ of order $\log(16T/\rho)$ reduces the sufficient iteration budget for attaining the fast population risk rate without increasing the order of the sample-gradient complexity. Beyond this point, the iteration budget no longer improves, while the sample-gradient complexity increases with $B$. Choosing $\eta T\asymp n$ and noting $\eta\lesssim1$, we have $T\gtrsim n$, and the definitions of $\varepsilon_0$ and $\rho$ give $\log(16T/\rho)\asymp\log(16T/\delta)+\log m$. Therefore, this critical batch size is of the same order as in the optimization setting, up to an additional $\log m$ term.

\section{Experiments}\label{sec:experiments}
We conduct simulation and real-world experiments to examine the trends predicted in Section~\ref{sec:implications}. We study how the batch size affects the admissible step size and the iteration and sample-gradient complexities of reaching a target training loss and a target test loss. Since our theoretical conditions are sufficient rather than necessary, we focus on the qualitative trends predicted by the theory. 
\begin{figure*}[t]
\centering
\includegraphics[width=\textwidth]{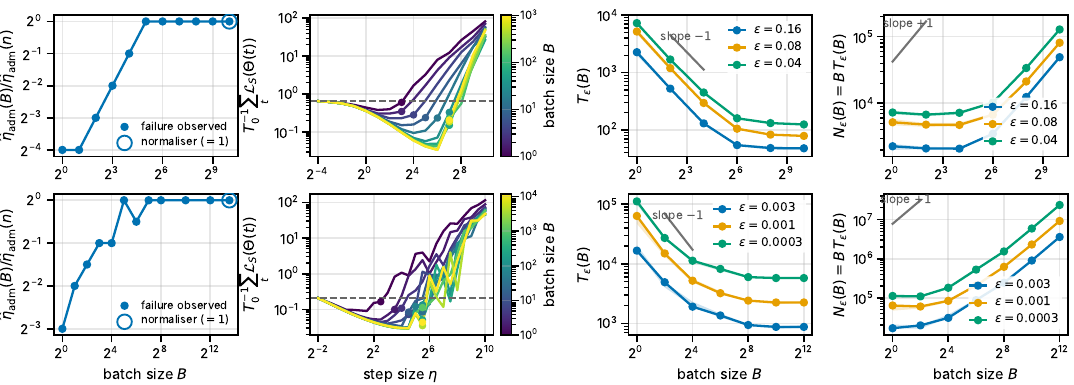}
\caption{Effect of batch size on the admissible step size and optimization complexity.
Top row: simulation. Bottom row: MNIST.
First panel: the empirical admissible step size $\widehat\eta_{\mathrm{adm}}(B)$, normalized by its value at $B=n$; filled markers indicate a failure observed within the step-size grid, as was the case for every batch size shown, and the open circle marks $B=n$ used for normalization.
Second panel: the trajectory-averaged training loss $T_0^{-1}\sum_{t<T_0}\mathcal L_S(\Theta(t))$ versus the step size, one curve per batch size as given by the colour bar; the dot on each curve marks $\widehat\eta_{\mathrm{adm}}(B)$, and the dashed line is the median across batch sizes of this loss at the smallest step size.
Two right panels: the iteration complexity $T_\epsilon(B)$ and sample-gradient complexity $N_\epsilon(B)$ for three target training losses, with reference lines of slopes $-1$ and $+1$.
All panels report the median and interquartile range across seeds; the two rows cover different ranges of $B$ and $\eta$.}
\label{fig:optimization}
\end{figure*}

\begin{figure*}[t]
\centering
\includegraphics[width=0.9\textwidth]{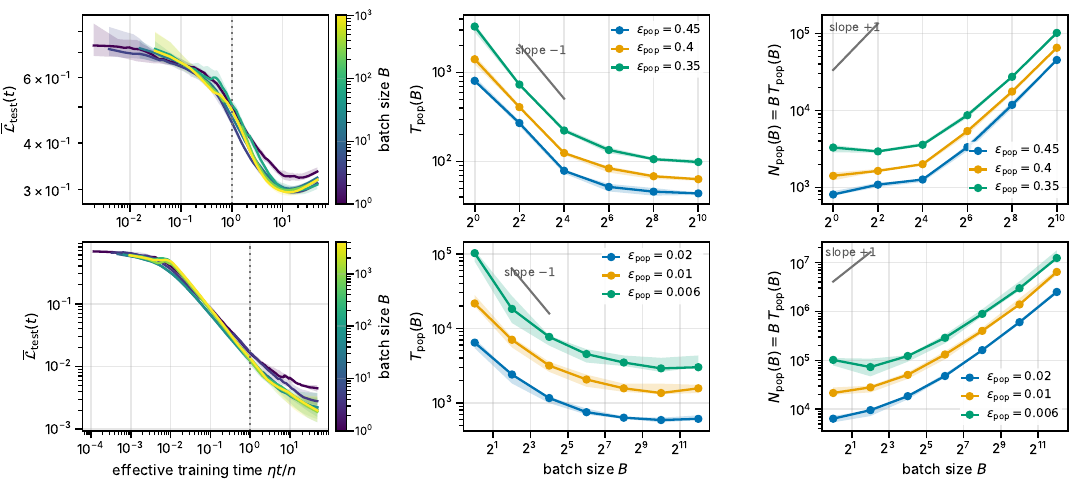}
\caption{Effect of batch size on population risk and computational complexity.
Top row: simulation. Bottom row: MNIST.
Left panel: the trajectory-averaged test loss $\overline{\mathcal L}_{\mathrm{test}}(t)$ versus the normalized effective training time $\eta t/n$, one curve per batch size as given by the colour bar, with a dotted vertical line at $\eta t=n$.
Middle and right panels: the population iteration complexity $T_{\mathrm{pop}}(B)$ and sample-gradient complexity $N_{\mathrm{pop}}(B)$, with reference lines of slopes $-1$ and $+1$.
All panels report the median and interquartile range across seeds; the two rows cover different ranges of $B$ and $\eta t/n$.}
\label{fig:population}
\end{figure*}

\subsection{Experimental Setup}\label{sec:exp-setup}

We first describe the datasets and model configurations. For synthetic data, we use the logistic classification setting of \cite{wang2026optimization} with $n=1024$ training samples, $1000$ test samples, and input dimension $d=10$. The ground-truth logit is generated using $k=4$ triangular basis functions, with scale $s=4$ and Gaussian noise of standard deviation $0.1$. We use the two-layer KAN with $m=32$, $p=8$ cubic B-splines, and $\sigma=\tanh$. For MNIST data, we consider binary classification of MNIST digits $0$ and $1$, using $n=12000$ randomly selected training samples and $1000$ test samples. We use the raw $28\times28$ pixels as input, so that $d=784$, with pixel values rescaled to $[-1,1)$. The two-layer KAN has $m=16$, $p=8$ cubic B-splines, and $\sigma=\tanh$. For both datasets, mini-batches are sampled uniformly without replacement at each iteration. Within each seed, the dataset and initialization are shared across configurations. For the optimization and population risk experiments, we set $\eta=\widehat\eta_{\mathrm{adm}}(B)/4$ and run mini-batch SGD until $\eta T=48n$, using ten independent seeds for synthetic data and five for MNIST.

\medskip

\noindent\textit{(a) Step-size selection.}
We first examine how the batch size affects the empirical admissible step size.
For the synthetic data, we consider $B\in\{2^j\}_{j=0}^{10}$ and $\eta\in\{2^j\}_{j=-4}^{10}$.
For MNIST, we consider $B\in\{1,2,4,8,16,32,64,128,256,1024,4096,n\}$ and $\eta\in\{2^{j/2}\}_{j=-4}^{20}$.
In both cases, we run mini-batch SGD for $T_0=1024$ iterations and record the trajectory-averaged training loss
$T_0^{-1}\sum_{t<T_0}\mathcal L_S(\Theta(t))$.
We use five seeds for the synthetic data, with coupled mini-batch sampling across configurations. For MNIST, we use five seeds for $B\le4096$ and three for $B=n$.
A run is successful if its averaged loss does not exceed that at the smallest step size under the same batch size and seed.
We define
\[
\widehat\eta_{\mathrm{adm}}(B)=
\max\big\{\eta :
\text{at least }80\%\text{ of the runs succeed at every step size up to }\eta
\big\}.
\]

\medskip

\noindent\textit{(b) Optimization complexity.}
We evaluate the iteration and sample-gradient complexities for reaching a target training loss $\epsilon$, defined by
\[
T_\epsilon(B)=\min\{t:\mathcal L_S(\Theta(t))\le\epsilon\},
\qquad
N_\epsilon(B)=BT_\epsilon(B).
\]
We use $B\in\{1,4,16,64,256,1024\}$ and $\epsilon\in\{0.16,0.08,0.04\}$ for the synthetic data, and $B\in\{1,4,16,64,256,1024,4096\}$ and $\epsilon\in\{0.003,0.001,0.0003\}$ for MNIST.
We report the median and interquartile range across seeds.

\medskip

\noindent\textit{(c) Population risk complexity.}
We evaluate the trajectory-averaged test loss $\overline{\mathcal L}_{\mathrm{test}}(t)
=\frac1t\sum_{s=0}^{t-1}\mathcal L_{\mathrm{test}}(\Theta(s))$. 
For an empirically attainable test-loss level $\epsilon_{\mathrm{pop}}$, define
\[
T_{\mathrm{pop}}(B)
=\min\{t:\overline{\mathcal L}_{\mathrm{test}}(t)
\le\epsilon_{\mathrm{pop}}\},
\qquad
N_{\mathrm{pop}}(B)=BT_{\mathrm{pop}}(B).
\]
Using the same configurations as in the optimization experiments, we consider
$\epsilon_{\mathrm{pop}}\in\{0.45,0.40,0.35\}$ for the synthetic data and
$\epsilon_{\mathrm{pop}}\in\{0.02,0.01,0.006\}$ for MNIST.

\subsection{Experimental Results}

\medskip

\noindent\textit{(a) Step size and batch size.} 
The left panels of Figure~\ref{fig:optimization} show that the empirical admissible step size $\widehat\eta_{\mathrm{adm}}(B)$ initially increases with the batch size $B$ before approaching a plateau on both datasets. 
The initial increase is approximately linear in the simulation.
The training loss curves further show that larger batch sizes tolerate larger step sizes before the loss increases sharply, but this improvement eventually saturates.
These observations are qualitatively consistent with the two-regime behavior predicted in Section~\ref{subsec:batch-step}.

\medskip

\noindent\textit{(b) Optimization complexity.} The right panels of Figure~\ref{fig:optimization} show similar trends for the synthetic data and MNIST.
The iteration complexity $T_\epsilon(B)$ initially decreases with the batch size $B$ before approaching a plateau, whereas the sample-gradient complexity $N_\epsilon(B)$ remains relatively stable for small $B$ and increases for larger ones.
These observations are qualitatively consistent with the two-regime behavior predicted in Section~\ref{subsec:batch-cost}.

\medskip

\noindent\textit{(c) Population risk complexity.} 
Figure~\ref{fig:population} shows that the trajectory-averaged test losses $\overline{\mathcal L}_{\mathrm{test}}(t)$ initially decrease and exhibit similar trends across $B$ when plotted against the normalized effective training time $\eta t/n$. 
In the simulation, the test loss increases at later stages, which may be attributed to overfitting during prolonged training. Moreover, for both datasets, the population iteration complexity $T_{\mathrm{pop}}(B)$ initially decreases before approaching a plateau, while the sample-gradient complexity $N_{\mathrm{pop}}(B)$ remains relatively stable for small $B$ and increases for larger ones. These trends are qualitatively consistent with the sufficient complexity bounds in Section~\ref{subsec:batch-cost}.

\section{Proofs of the Main Results}\label{proof}
In this section, we provide the proofs of our main results.
We first collect the local gradient and curvature estimates for two-layer KANs in Section~\ref{proof:geo}. In Section~\ref{proof:tra}, we establish the trajectory-localization ingredients for mini-batch SGD.
We then prove the optimization guarantees in Section~\ref{subsec:proof-opt}. Finally, in Section~\ref{sec:appe-gen}, we develop the stability analysis and derive the corresponding generalization and population risk bounds.

\subsection{Local Geometry of Kolmogorov–Arnold Networks}\label{proof:geo}
We collect the local gradient and Hessian bounds for two-layer KANs established in the preliminary version \cite{wang2026optimization}. These results characterize the local geometry of the empirical risk and will be used throughout the optimization and generalization analyses.

For convenience, we first rewrite the two-layer KAN in matrix form. For any scalar $v\in\R$, define $\bh(v):=[b_1(v),\ldots,b_p(v)]^\top\in\R^p$. For any $s\in\mathbb{N}$ and $\bu=[u_1,\ldots,u_s]^\top\in\R^s$, we extend this notation componentwise by $\bh(\bu):=[\bh(u_1)^\top,\ldots,\bh(u_s)^\top]^\top\in\R^{sp}$. Denoting $\bA=[\ba_1,\ldots,\ba_m]^\top\in\R^{m\times dp}$ and $\bu(\bx)=[u_1(\bx),\ldots,u_m(\bx)]^\top=\sigma\big(\bA\bh(\bx)/\sqrt{d}\big)$, where $\sigma$ is applied componentwise, we can rewrite $f_\Theta$ as
\[
f_\Theta(\bx)=\frac{1}{\sqrt{m}}\,\bc^\top\bh\big(\bu(\bx)\big).
\]

For any $\delta\in(0,1)$, define the initialization event
\[
\mathcal{E}_{\mathrm{init}}(\delta):=\Big\{\|\bc(0)\|_2\le 4\sqrt{pm}+2\sqrt{\log(2/\delta)},\ \max_{j\in[m]}\|\bc_j(0)\|_2\le 4\sqrt{p}+2\sqrt{\log(2m/\delta)}\Big\}.
\]
The following concentration bound is given in \cite[Corollary~B.2]{wang2026optimization}.
\begin{lemma}\label{cor:c}
With probability at least $1-\delta$ over the initialization $\bc(0)$, the event $\mathcal{E}_{\mathrm{init}}(\delta)$ holds. 
\end{lemma}

We next recall the uniform gradient and Hessian bounds from \cite[Lemma~C.1]{wang2026optimization}. These bounds will be used to control the local smoothness and curvature of the empirical risk.
Let $C_{\sigma,b}>0$ denote a constant depending only on $\sigma$ and $b$. 
\begin{lemma}[Gradient and Hessian]\label{lem:hessian}
Let $\delta\in(0,1)$.
On the event $\mathcal{E}_{\mathrm{init}}(\delta)$, for any $\Theta=(\ba,\bc)$ and any $\bx\in \X$, it holds that
    \[ \big\|\nabla f_\Theta(\bx)\big\|_2 \le C_{\sigma,b} \, p  \, \big( \sqrt{p} +\sqrt{ \log({1}/{\delta}) /m } + R_{\bc} \big), \]
    \begin{align}
        \big\|\nabla^2 f_{\Theta}(\bx)\big\|_2  &\le 2\big\|\partial_\bc\partial_\ba f_\Theta(\bx)\big\|_2 + \big\|\partial^2_\ba f_\Theta(\bx)\big\|_2 \label{eq:nabla^2} \\
        &\le   C_{\sigma, b} \, p^{\frac{ 3}{2}}m^{-\frac{1}{2}}\big(\sqrt{p} +  \sqrt{\log({m}/{\delta})}+ R_{\bc}\big) ,\nonumber
    \end{align} 
    where $R_{\bc}=\max_{j\in[m]}\|\bc_j(0) - \bc_j\|_2.$
\end{lemma}
We recall the corresponding eigenvalue bounds for the empirical risk Hessian from \cite[Proposition~C.2]{wang2026optimization}.
\begin{proposition}[Smoothness and Curvature]\label{pro:smooth}
Let $\delta\in(0,1)$. 
Assume $m\gtrsim \max\{\log(m/\delta),p\}$.
On the event $\mathcal{E}_{\mathrm{init}}(\delta)$,  it holds for any $\Theta$ and any training dataset $S$, that
    $$\lambda_{\min} \big( \nabla^2  \mathcal{L}_S( \Theta ) \big)   \ge  -  \frac{ C_{\sigma , b} \, p^{\frac{3}{2}} \big( \sqrt{\log(\frac{m}{\delta})}  +  \sqrt{p}  +  R_{\bc}\big)}{\sqrt{m}}  \mathcal{L}_S( \Theta )\quad  \text{ and }\quad \lambda_{\max}\big(\nabla^2 \mathcal{L}_S( \Theta )\big)  \le   C_{\sigma,b } \,  p^2  \big(  p + R_{\bc}^2 \big).$$ 
\end{proposition}
Finally, we establish a uniform bound on the network output at initialization.
\begin{lemma}\label{lem:f0}
    Let $\delta\in(0,1/2)$.
    Assume that $m\gtrsim pd$.
    Then, with probability at least $1-2\exp(-m) - \delta$ over $\Theta(0)$, it holds that
    \begin{align*}
        \sup_{\bx\in\X}\big|f_{\Theta(0)}(\bx)\big| \le C_{\sigma,b}p\sqrt{\log\big(1/\delta\big)}.
    \end{align*}
\end{lemma}
\begin{proof}
Denote $\bA(0)=[\ba_1(0),\ldots,\ba_m(0)]^\top\in\R^{m\times dp}$. Since $\ba_j(0)\sim\N(0,\bfI_{dp})$ independently for each $j\in[m]$, Theorem~4.4.5 in \cite{vershynin2018high} implies that, with probability at least $1-2\exp(-m)$ over $\bA(0)$,
\begin{align}\label{eq:bound_A0}
\|\bA(0)\|_2\le C(\sqrt{m}+\sqrt{dp}).
\end{align}

For $\bx\in\X$, let $\bu(\bx)=\sigma\big(\bA(0)\bh(\bx)/\sqrt{d}\big)$ denote the hidden units at initialization, with coordinates $u_j(\bx)$. For any $\bx,\bx'\in\X$, it holds that
\begin{align*}
\big\|\bh(\bu(\bx))-\bh(\bu(\bx'))\big\|_2
&=\Big(\sum_{j=1}^m\big\|\bh(u_j(\bx))-\bh(u_j(\bx'))\big\|_2^2\Big)^{1/2}
\le B_b'\sqrt{p}\,\|\bu(\bx)-\bu(\bx')\|_2\\
&\le B_\sigma'B_b'\sqrt{\frac{p}{d}}\big\|\bA(0)\big(\bh(\bx)-\bh(\bx')\big)\big\|_2
\le B_\sigma'B_b'\sqrt{\frac{p}{d}}\,\|\bA(0)\|_2\,\|\bh(\bx)-\bh(\bx')\|_2\\
&\le CB_\sigma'B_b'\sqrt{\frac{p}{d}}\,(\sqrt{m}+\sqrt{dp})\,\|\bh(\bx)-\bh(\bx')\|_2
\le C_{\sigma,b}\,p\sqrt{\frac{m}{d}}\,\|\bx-\bx'\|_2,
\end{align*}
where the first, second, and last inequalities use Assumption~\ref{ass:sigma}, the last one also uses $m\gtrsim dp$, and the second-to-last one uses \eqref{eq:bound_A0}.

Fix an $\bA(0)$ for which \eqref{eq:bound_A0} holds. All probabilities and $\psi_2$-norms below are conditional on this $\bA(0)$. Note that $f_{\Theta(0)}(\bx)=\langle\bc(0),\bh(\bu(\bx))\rangle/\sqrt{m}$ with $\bc(0)\sim\N(0,\bfI_{mp})$ independent of $\bA(0)$. Hence, by the above inequality, for any $\bx,\bx'\in\X$,
\[
\|f_{\Theta(0)}(\bx)-f_{\Theta(0)}(\bx')\|_{\psi_2}\le C_{\sigma,b}\frac{p}{\sqrt{d}}\|\bx-\bx'\|_2,
\]
see Definition~2.5.6 in \cite{vershynin2018high} for the $\psi_2$-norm. Therefore, the process $\{f_{\Theta(0)}(\bx)\}_{\bx\in\X}$ has sub-Gaussian increments with respect to the Euclidean metric in the sense of Definition~8.1.1 in \cite{vershynin2018high}, with $K=C_{\sigma,b}p/\sqrt{d}$.

Let $\mathsf{N}(\X,\epsilon)$ denote the covering number of $\X$ in the Euclidean metric at radius $\epsilon$. Since $\X$ is contained in the unit ball, $\mathrm{diam}(\X)\le2$ and $\mathsf{N}(\X,\epsilon)=1$ for $\epsilon\ge2$. By Theorem~8.1.6 in \cite{vershynin2018high}, with probability at least $1-\delta/2$ over $\bc(0)$,
\begin{align*}
\sup_{\bx,\bx'\in\X}\big|f_{\Theta(0)}(\bx)-f_{\Theta(0)}(\bx')\big|
&\le C_{\sigma,b}\frac{p}{\sqrt{d}}\Big(\int_0^2\sqrt{\log\mathsf{N}(\X,\epsilon)}\,d\epsilon+2\sqrt{\log(4/\delta)}\Big)\\
&\le C_{\sigma,b}\frac{p}{\sqrt{d}}\Big(\int_0^2\sqrt{d\log(1+4/\epsilon)}\,d\epsilon+2\sqrt{\log(4/\delta)}\Big)
\le C_{\sigma,b}\,p\Big(1+\sqrt{\frac{\log(1/\delta)}{d}}\Big),
\end{align*}
where the second inequality follows from the covering bound for the Euclidean ball in Corollary~4.2.13 of \cite{vershynin2018high}, applied with an $\epsilon/2$-net of the unit ball to obtain an $\epsilon$-net with centers in $\X$, and the last inequality uses $\delta<1/2$.

Fix any $\bx^*\in\X$. Then $f_{\Theta(0)}(\bx^*)\sim\N(0,s_{\bx^*}^2)$ with $s_{\bx^*}^2:=\|\bh(\bu(\bx^*))\|_2^2/m\le pB_b^2$. By (2.3) in \cite{vershynin2018high}, with probability at least $1-\delta/2$ over $\bc(0)$,
\[
|f_{\Theta(0)}(\bx^*)|\le s_{\bx^*}\sqrt{2\log(4/\delta)}\le B_b\sqrt{2p\log(4/\delta)}.
\]

Combining the above two bounds, with probability at least $1-\delta$ over $\bc(0)$, conditional on the fixed $\bA(0)$,
\[
\sup_{\bx\in\X}\big|f_{\Theta(0)}(\bx)\big|
\le\sup_{\bx\in\X}\big|f_{\Theta(0)}(\bx)-f_{\Theta(0)}(\bx^*)\big|+\big|f_{\Theta(0)}(\bx^*)\big|
\le C_{\sigma,b}\,p\sqrt{\log(1/\delta)},
\]
where we used $\delta<1/2$, so that $1\lesssim\sqrt{\log(1/\delta)}$ and $\log(4/\delta)\le3\log(1/\delta)$. Since \eqref{eq:bound_A0} holds with probability at least $1-2\exp(-m)$, the claimed bound holds with probability at least $1-2\exp(-m)-\delta$ over $\Theta(0)$.
\end{proof}

\subsection{Stochastic Trajectory Localization}\label{proof:tra}
In this subsection, we establish the main ingredients for controlling the stochastic trajectory of mini-batch SGD. We first derive a pathwise bound on the parameter drift.

\begin{lemma}\label{lem:update-ca}
Let $\{\Theta(t)\}_{t=0}^T$ be generated by   Algorithm~\ref{alg:minibatch-sgd}. 
 For all $k=0,\ldots,T-1$,
    \[
    \max_{j\in[m]} \big\|\bc_j(k+1)-\bc_j(0)\big\|_2 \le    \frac{\eta B_b\sqrt{p}}{\sqrt{m}} \sum_{t=0}^k \mathcal{L}_{B_t}(\Theta(t)).
    \]
\end{lemma}
\begin{proof}
Note that $f_\Theta (\bx) = \frac{1}{\sqrt{m}} \bc^\top \bh(\bu(\bx))$. It's obvious that \begin{align}\label{eq:partial_c_norm}
&\|\partial_{\mathbf c_j}f_\Theta(\mathbf x)\|_2\le \frac{\sqrt p B_b}{\sqrt m} \ \text{ and }\ \big\|\partial_\bc f_{\Theta}(\bx)\big\|_2 \le  \sqrt{p} B_{b}.
\end{align}
 %we have\begin{align*}\frac{\partial \bh(\bu(\bx))}{\partial \bu(\bx)}  =  \begin{bmatrix}   \bh'(u_1(\bx)) & \mathbf{0} &\cdots &  \mathbf{0}\\        \mathbf{0} &  \bh'(u_2(\bx))  &\cdots &  \mathbf{0}\\        \vdots & \vdots & \ddots & \vdots\\        \mathbf{0} & \mathbf{0} & \mathbf{0} &  \bh'(u_m(\bx))     \end{bmatrix} \end{align*}and\begin{align*}    \frac{\partial \bu(\bx)}{\partial \ba_i} = \begin{bmatrix}        \mathbf{0}\\        \vdots\\        \frac{1}{\sqrt{d}}\sigma'(\frac{1}{\sqrt{d}}\ba_i^\top \bh( \bx))\bh(\bx)^\top\\        \vdots\\        \mathbf{0}    \end{bmatrix} .\end{align*} 
%According to the chain rule, for any $i\in[m]$, it holds that \YL maybe the following inequality is not needed\YLe\begin{align}\label{eq:partiala} &\partial_{\ba_i} f_{\Theta}(\bx) = \frac{\partial f_{\Theta}(\bx)}{\partial \bh(\bu(\bx))} \ \frac{\partial \bh(\bu(\bx))}{\partial \bu(\bx)} \ \frac{\partial \bu(\bx)}{\partial \ba_i}  =\frac{1}{\sqrt{m d}} \big\langle \bc_i, \bh'(u_i(\bx)) \big\rangle   \sigma'\big(\frac{1}{\sqrt{d}}\ba_i^\top\bh(\bx)\big)\bh(\bx)^\top.\end{align}
For any $j\in[m]$, the mini-batch SGD update gives
\begin{align*}
 \big\|\bc_j(k+1)-\bc_j(k)\big\|_2
&=\eta \big\| \partial_{\bc_j}\mathcal{L}_{B_k}(\Theta(k)) \big\|_2 \le\frac{\eta}{B}\sum_{i\in B_k}\big|\ell'(y_i f_{\Theta(k)}(\bx_i))\big|\big\| \partial_{\bc_j} f_{\Theta(k)}(\bx_i) \big\|_2\\
&\le\frac{\eta B_b\sqrt{p}}{\sqrt{m}}\frac{1}{B}\sum_{i\in B_k}\big|\ell'(y_i f_{\Theta(k)}(\bx_i))\big|
\le\frac{\eta B_b\sqrt{p}}{\sqrt{m}}\mathcal{L}_{B_k}(\Theta(k)),
\end{align*}
where the second inequality follows from \eqref{eq:partial_c_norm}, and the last inequality uses the self-boundedness property $|\ell'(v)|\le\ell(v)$.

Summing the above inequality over $t=0,\ldots,k$ yields
\begin{align}\label{eq:ck-c0}
\big\|\bc_j(k+1)-\bc_j(0)\big\|_2
&\le \frac{\eta B_b\sqrt{p}}{\sqrt{m}} \sum_{t=0}^k \mathcal{L}_{B_t}(\Theta(t)).
\end{align}
Taking the maximum over $j\in[m]$ proves the lemma.
\end{proof}

\iffalse
Let $\mathcal{F}_t$ denote the sigma-field generated by the initialization
and the mini-batches $B_0,\ldots,B_{t-1}$, so that $\Theta(t)$ is
$\mathcal{F}_t$-measurable.
Define the stochastic fluctuation
\[
\xi_t
:=
\mathcal{L}_{B_t}(\Theta(t))
-
\mathcal{L}_S(\Theta(t)).
\]
The following lemma characterizes its conditional mean and variance.

\begin{lemma}\label{lem:minibatch-fluctuation}
Suppose that $B_t$ is sampled uniformly from all subsets of $[n]$ with
cardinality $B$, independently of $\mathcal{F}_t$. Then
\[\mathbb{E}\big[\xi_t\mid\mathcal{F}_t\big]=0,\]
\[\mathbb{E}\big[\xi_t^2\mid\mathcal{F}_t\big]=\frac{n-B}{B(n-1)}\frac{1}{n}\sum_{i=1}^n\left(\ell\bigl(y_i f_{\Theta(t)}(\bx_i)\bigr)-\mathcal{L}_S(\Theta(t))\right)^2.
\]
\end{lemma}

\begin{proof}
Conditioned on $\mathcal{F}_t$, the iterate $\Theta(t)$ is fixed.
For simplicity, denote $\ell_i(t) := \ell\bigl(y_i f_{\Theta(t)}(\bx_i)\bigr)$ and $\bar{\ell}_t := \frac{1}{n}\sum_{i=1}^n\ell_i(t) = \mathcal{L}_S(\Theta(t)).$
Since $B_t$ is a uniformly sampled subset of $[n]$ of cardinality $B$,
\[
\mathbb{E}\big[ \mathcal{L}_{B_t}(\Theta(t)) \mid\mathcal{F}_t \big]
= \frac{1}{n}\sum_{i=1}^n\ell\bigl(y_i f_{\Theta(t)}(\bx_i)\bigr)
= \mathcal{L}_S(\Theta(t)) ,
\]
which proves
$\mathbb{E}[\xi_t\mid\mathcal{F}_t]=0$.

Moreover, by the variance formula for sampling without replacement,
\[
\mathbb{E}\big[\xi_t^2\mid\mathcal{F}_t\big]
=
\frac{n-B}{B(n-1)}\frac{1}{n} \sum_{i=1}^n \bigl(\ell\bigl(y_i f_{\Theta(t)}(\bx_i)\bigr)-\mathcal{L}_S(\Theta(t))\bigr)^2.
\]
The proof is completed. 
\end{proof}
\fi

Let $\mathcal{F}_t$ denote the sigma-field generated by the initialization and the mini-batches $B_0,\ldots,B_{t-1}$. 
We use $\E_{B_t}$ to denote expectation with respect to the fresh mini-batch $B_t$, conditional on $\mathcal{F}_t$. 
Define the mini-batch gradient fluctuation
\[
\Delta_t := \nabla\mathcal{L}_{B_t}(\Theta(t))
- \nabla\mathcal{L}_S(\Theta(t)).
\]
The following lemma controls its conditional first and second moments.
Let $R_{\bc,t} = \max_{j\in[m]}\|\bc_j(t)-\bc_j(0)\|_2$ 
and
\[ G_t = C_{\sigma,b}\, p
\Big(\sqrt{p}+\sqrt{\frac{\log(1/\delta)}{m}}+R_{\bc,t}\Big).\]
\begin{lemma}\label{lem:gradient-fluctuation}
Suppose $B_t$ is sampled uniformly from all subsets of $[n]$ with
cardinality $B$, independently of $\mathcal{F}_t$. Then \[\E_{B_t}\big[\Delta_t\mid\mathcal{F}_t\big]=0.\] 
Further, for any $\delta\in(0,1)$, on the event $\mathcal{E}_{\mathrm{init}}(\delta)$, 
\[\E_{B_t}\big[ \|\Delta_t\|_2^2 \mid \mathcal{F}_t \big]
\le \frac{n-B}{B(n-1)} G_t^2\mathcal{L}_S(\Theta(t)).
\]
\end{lemma}
\begin{proof}
Conditioned on $\mathcal{F}_t$, the iterate $\Theta(t)$ is fixed.
For notational simplicity, define $g_i(t) =  \nabla \ell\bigl(y_i f_{\Theta(t)}(\bx_i)\bigr) $ and $\bar g(t) = \frac{1}{n}\sum_{i=1}^n g_i(t)   =  \nabla\mathcal{L}_S(\Theta(t))$. 
Then \[\Delta_t = \frac{1}{B}\sum_{i\in B_t}g_i(t)-\bar g(t)    = \frac{1}{B}\sum_{i\in B_t} \big(g_i(t)-\bar g(t)\big).\] 
Since $B_t$ is sampled uniformly from all subsets of $[n]$ with
cardinality $B$, 
\[\E_{B_t}\big[ \nabla\mathcal{L}_{B_t}(\Theta(t))
\mid \mathcal{F}_t \big]
= \frac{1}{n}\sum_{i=1}^n g_i(t)
= \nabla\mathcal{L}_S(\Theta(t)),
\]
which implies $\E_{B_t}\big[\Delta_t\mid\mathcal{F}_t\big]=0$. 

We next compute the conditional second moment.
Let $h_i(t)=g_i(t)-\bar g(t)$,  then  $ \sum_{i=1}^n h_i(t)=0$. 
For uniform sampling without replacement, $ \mathbb{P}(i\in B_t)=\frac{B}{n}$ and 
\[  \mathbb{P}(i,j\in B_t)  =  \frac{B(B-1)}{n(n-1)},
    \quad \text{for any } \  i\neq j.
\]
Hence,
\begin{align*}
&\E_{B_t}\big[ \|\Delta_t\|_2^2 \mid\mathcal{F}_t \big]
 = \frac{1}{B^2}
\, \E_{B_t}\Big[ \Big\| \sum_{i\in B_t}h_i(t) \Big\|_2^2 \bigm|\mathcal{F}_t \Big] = \frac{1}{B^2} \Big[ \frac{B}{n} \sum_{i=1}^n\|h_i(t)\|_2^2
+ \frac{B(B-1)}{n(n-1)} \sum_{i\neq j}
\langle h_i(t),h_j(t)\rangle \Big].
\end{align*}
Since $\sum_{i=1}^n h_i(t)=0$, we have $\sum_{i\neq j}  \langle h_i(t),h_j(t)\rangle   =  -\sum_{i=1}^n\|h_i(t)\|_2^2$.  
Substituting this into the above observation yields
\begin{align*}
\E_{B_t}\big[ \|\Delta_t\|_2^2 \mid\mathcal{F}_t \big]
%&= \frac{1}{B^2} \Big(\frac{B}{n} - \frac{B(B-1)}{n(n-1)} \Big)\sum_{i=1}^n\|h_i(t)\|_2^2 \\
&=
\frac{n-B}{B(n-1)}
\frac{1}{n}
\sum_{i=1}^n
\|g_i(t)-\bar g(t)\|_2^2.
\end{align*}
Noting that 
\[  \frac{1}{n} \sum_{i=1}^n  \|g_i(t)-\bar g(t)\|_2^2  =  \frac{1}{n}\!\sum_{i=1}^n  \|g_i(t)\|_2^2
- \|\bar g(t)\|_2^2  \le 
\frac{1}{n} \sum_{i=1}^n \|g_i(t)\|_2^2. \]
Therefore,
\[ \E_{B_t}\big[ \|\Delta_t\|_2^2 \mid\mathcal{F}_t \big]
\le \frac{n-B}{B(n-1)} \frac{1}{n} \sum_{i=1}^n
\|\nabla \ell\bigl(y_i f_{\Theta(t)}(\bx_i)\bigr)\|_2^2. \]
On the event $\mathcal{E}_{\mathrm{init}}(\delta)$, by Lemma~\ref{lem:hessian} and Assumption~\ref{ass:loss},
\[
\begin{aligned}
\big\|\nabla\ell\bigl(y_i f_{\Theta(t)}(\bx_i)\bigr)\big\|_2^2
&=
|\ell'(y_i f_{\Theta(t)}(\bx_i))|^2
\|\nabla f_{\Theta(t)}(\bx_i)\|_2^2 \le
G_t^2\ell(y_i f_{\Theta(t)}(\bx_i)).
\end{aligned}
\]
Averaging over $i\in[n]$ completes the proof.
\end{proof}

\subsection{Proofs of Optimization Guarantees}
\label{subsec:proof-opt}

In this subsection, we prove the optimization guarantees for mini-batch SGD.  
%The proof follows a reference-point argument. 
The main additional difficulty is that the mini-batch gradient contains a conditionally centered fluctuation, which contributes both a martingale term and a quadratic fluctuation term to the one-step potential recursion.
We control these terms on a suitable high-probability event and then establish the trajectory localization by simultaneous induction on the iteration index.

We begin by introducing the following local quasi-convexity property.  
Denote $[\Theta_1,\Theta_2] = \{\alpha\Theta_1 + (1-\alpha) \Theta_2 : \alpha\in[0,1]\}$ as the line segment between $\Theta_1$ and $\Theta_2$.
\begin{lemma}[Local quasi-convexity property \cite{taheri2024generalization}]\label{lem:quasi-convexity}
   Let $G:\R^d\to\R_+$ be a twice differentiable function, and let $\Theta_1,\Theta_2\in\R^d$ satisfy $\|\Theta_1-\Theta_2\|_2\le D<\sqrt{2/\kappa}$ and $\lambda_{\min}(\nabla^2G(\mathcal V))\ge-\kappa G(\mathcal V)$ for all $\mathcal V\in[\Theta_1,\Theta_2]$.   Let $\tau:=(1-D^2\kappa/2)^{-1}$.
    Then, 
    \[ \max_{\mathcal{V} \in [\Theta_1,\Theta_2]} G(\mathcal{V}) \le \tau \big(G(\Theta_1) + G(\Theta_2) \big). \]
\end{lemma}

We use the following time-uniform Freedman-type inequality, which involves the cumulative conditional variance directly, rather than an a priori deterministic upper bound.
It follows from the exponential supermartingale argument underlying Freedman's inequality \cite{freedman1975tail}; see also \cite[Section~3]{beygelzimer2011contextual} for a related variance-adaptive inequality. %\YL there is a subtle difference here: it seems that Freedman's inequality uses an upper bound on the conditional variance, while here we use the conditional variance. This difference was also noted in this paper https://arxiv.org/abs/1002.4058 (the first paragraph of Section 3)\YLe
\begin{lemma}[Time-uniform Freedman-type inequality]\label{lem:freedman}
Let $\{\mathcal{F}_t\}_{t\ge0}$ be a filtration, and let $\{X_t\}_{t=0}^{T-1}$ be a martingale difference sequence adapted to $\{\mathcal{F}_{t+1}\}_{t\ge0}$, i.e., $\E[X_t\mid\mathcal{F}_t]=0$ for all $ t=0,\ldots,T-1.$ 
Suppose that $|X_t|\le R$  almost surely for all $t$. Define $V_k:=\sum_{t=0}^k\E\left[X_t^2\mid\mathcal{F}_t\right]$ for $ k=0,\ldots,T-1.$ 
Then, for any $\delta\in(0,1)$ and any fixed  $\lambda\in(0,3/R)$, with probability at least $1-\delta$,
simultaneously for all $k=0,\ldots,T-1$,
\[\Big|\sum_{t=0}^k X_t\Big|
\le\frac{\lambda}{2(1-\lambda R/3)}V_k+\frac{\log(2/\delta)}{\lambda}.
\] 
\end{lemma}

\begin{proof}
We include the proof for completeness, since the statement differs from the classical form of Freedman's inequality in \cite{freedman1975tail}, where $V_k$ is replaced by an a priori deterministic upper bound. 
For any fixed $\lambda\in(0,3/R)$, the conditional moment-generating function satisfies (see, e.g., \cite[Section~2.8]{boucheron2013concentration})
\[
\E[e^{\lambda X_t}\mid\mathcal F_t]
\le
\exp\Big(
\frac{\lambda^2}{2(1-\lambda R/3)}
\E[X_t^2\mid\mathcal F_t]
\Big).
\]
Consequently, setting $c:=\lambda^2/(2(1-\lambda R/3))$ and $M_k=\exp\big(\lambda\sum_{t=0}^{k}X_t-c\,V_k\big)$, with the conventions $\sum_{t=0}^{-1}X_t=0$ and $V_{-1}=0$ so that $M_{-1}=1$, we obtain a nonnegative supermartingale with respect to $\{\mathcal F_{k+1}\}_{k\ge-1}$. 
Indeed, $M_{k-1}$ is $\mathcal F_k$-measurable, and so is $V_k-V_{k-1}=\E[X_k^2\mid\mathcal F_k]$, whence
\[
\E[M_k\mid\mathcal F_k]
=M_{k-1}\,e^{-c\,\E[X_k^2\mid\mathcal F_k]}\,
\E[e^{\lambda X_k}\mid\mathcal F_k]
\le M_{k-1},
\]
where the inequality uses the moment generating function bound above.

By Ville's inequality for nonnegative supermartingales \cite{howard2020timeuniform}, we know $\Pr\big(\exists\,k<T:\ M_k\ge 2/\delta\big)\le\frac{\delta}{2}$. 
On the complementary event we have $\lambda\sum_{t=0}^{k}X_t-c\,V_k<\log(2/\delta)$ for every $k<T$, that is,
\[
\sum_{t=0}^{k}X_t
<\frac{\lambda}{2(1-\lambda R/3)}V_k+\frac{\log(2/\delta)}{\lambda}.
\]
Applying the same argument to $\{-X_t\}$, which satisfies the same assumptions with the same $R$ and the same conditional variances, and taking a union bound over the two events completes the proof.
\end{proof}

Now, we give the proof of our general optimization bounds in Theorem~\ref{thm:opt-error} for Algorithm~\ref{alg:minibatch-sgd}. 
\begin{proof}[Proof of Theorem~\ref{thm:opt-error}] 
For $t\in\{0,\ldots,T\}$, let $\mathcal{H}_t$ denote the
localization event
\[\|\Theta(s)- \Theta^*\|_2\le\sqrt{2}\Lambda_{\Theta^*},\quad 
\max_{j\in[m]}\|\bc_j(s)-\bc_j(0)\|_2\le 1 \]
for all $0\le s\le t$. 
We will establish $\mathcal{H}_t$ for all $t\le T$ by simultaneous induction on the iteration index. The proof proceeds in five steps. 

\bigskip

\noindent\textit{Step 1: One-step stochastic potential recursion.}

\smallskip

By Lemma~\ref{cor:c}, the event $\mathcal{E}_{\mathrm{init}}(\delta/8)$ holds with probability at least
$1-\delta/8$. In this  step, we work on this event.  
Suppose that $\mathcal{H}_t$ holds for some $t<T$.
Then, by Lemma~\ref{lem:hessian}, for all $s\le t$, 
\[ \|\nabla f_{\Theta(s)}(\bx)\|_2 \le G_0,
\qquad
\bx\in\mathcal X. 
\] 
We next derive a comparison inequality between the current iterate $\Theta(s)$ and the reference point $\Theta^*$.
For $\alpha\in[0,1]$, let $\Theta_{\alpha,s} := \alpha\, \Theta(s)+(1-\alpha)\Theta^*$. 
By the induction hypothesis,
\[ \|\Theta(s)-\Theta(0)\|_2\le\|\Theta(s)-\Theta^*\|_2+\|\Theta^*-\Theta(0)\|_2 \le 3\Lambda_{\Theta^*}.
\]
Consequently, $\|\Theta_{\alpha,s}-\Theta(0)\|_2
\le 3\Lambda_{\Theta^*}$ for all $\alpha\in[0,1]$. 
In particular, $\max_{j\in[m]}
\big\|[\bc_{\alpha,s}]_j-\bc_j(0)\big\|_2
\le
3\Lambda_{\Theta^*}$. 
Therefore, under the condition $m\gtrsim \max\{\log(m/\delta),p\}$, Proposition~\ref{pro:smooth} gives
\[
\lambda_{\min}\left(\nabla^2\mathcal{L}_S(\Theta_{\alpha,s})\right)\ge-\nu_{\Lambda_{\Theta^*}}\mathcal{L}_S(\Theta_{\alpha,s}),\qquad \alpha\in[0,1],
\]
where $\nu_{\Lambda_{\Theta^*}}=C_{\sigma,b}\, p^{3/2}\big(\sqrt{p}+\sqrt{\log(8m/\delta)}+3\Lambda_{\Theta^*}\big) m^{-1/2} $. 

Since $\|\Theta(s)-\Theta^*\|_2^2 \le 2\Lambda_{\Theta^*}^2$  and $\nu_{\Lambda_{\Theta^*}} \Lambda_{\Theta^*}^2\le 1/8$ (ensured by the condition of $m$), Lemma~\ref{lem:quasi-convexity} implies
\begin{align}\label{eq:segment-loss-control}
\max_{\alpha\in[0,1]}\mathcal{L}_S(\Theta_{\alpha,s}) &\le\frac43\left(\mathcal{L}_S(\Theta(s))+\mathcal{L}_S(\Theta^*)\right).
\end{align}

On the other hand, Taylor's theorem along the line segment between $\Theta(s)$ and $\Theta^*$ yields
\begin{align*}
\mathcal{L}_S(\Theta^*)
\ge\, &
\mathcal{L}_S(\Theta(s))+\left\langle\nabla\mathcal{L}_S(\Theta(s)),\Theta^*-\Theta(s)\right\rangle -\frac{\nu_{\Lambda_{\Theta^*}}}{2}\|\Theta(s)-\Theta^*\|_2^2\max_{\alpha\in[0,1]}\mathcal{L}_S(\Theta_{\alpha,s}).
\end{align*}
Combining this inequality with \eqref{eq:segment-loss-control} gives
\begin{align*}
  & \left\langle \nabla\mathcal{L}_S(\Theta(s)),  \Theta(s)-\Theta^* \right\rangle  \ge  \mathcal{L}_S(\Theta(s)) - \mathcal{L}_S(\Theta^*)  - \frac{2\nu_{\Lambda_{\Theta^*}}}{3} \|\Theta(s)-\Theta^*\|_2^2
\left( \mathcal{L}_S(\Theta(s)) + \mathcal{L}_S(\Theta^*) \right).
\end{align*}
From the condition $m\gtrsim p^3\Lambda_{\Theta^*}^4 \big( \sqrt p + \sqrt{\log ( {8m}/{\delta} )}+ 3\Lambda_{\Theta^*} \big)^2$, it holds
\[ \frac{2\nu_{\Lambda_{\Theta^*}}}{3} \|\Theta(s)-\Theta^*\|_2^2 \le
\frac{4\nu_{\Lambda_{\Theta^*}}\Lambda_{\Theta^*}^2}{3}
\le \frac16,
\]
and we then conclude that
\begin{equation}\label{eq:local-comparator}
\left\langle
\nabla\mathcal{L}_S(\Theta(s)),
\Theta(s)-\Theta^*
\right\rangle
\ge
\frac56
\mathcal{L}_S(\Theta(s))
-
\frac76
\mathcal{L}_S(\Theta^*).
\end{equation} 
Moreover, by Jensen's inequality and Assumption~\ref{ass:loss},
\begin{align}
&\|\nabla\mathcal{L}_S(\Theta(s))\|_2^2
 \le\frac1n\sum_{i=1}^n\left\|\nabla\ell\big(y_if_{\Theta(s)}(\bx_i)\big)\right\|_2^2 \le G_0^2\frac1n\sum_{i=1}^n\left|\ell'\big(y_if_{\Theta(s)}(\bx_i)\big)\right|^2 
\le G_0^2
\mathcal{L}_S(\Theta(s)),
\label{eq:self-bounded-full-gradient}
\end{align}
where we have used $|\ell'(u)|^2\le|\ell'(u)|\le\ell(u)$.

Recall that $\Delta_s = \nabla\mathcal{L}_{B_s}(\Theta(s)) - \nabla\mathcal{L}_S(\Theta(s))$. 
From the mini-batch SGD update rule, we know
\begin{align*}%\label{eq:one-step-distance}
& \|\Theta(s+1)-\Theta^*\|_2^2= \|\Theta(s)-
\eta\left(\nabla\mathcal{L}_S(\Theta(s))+\Delta_s\right) -\Theta^*\|_2^2\nonumber\\
&=  \|\Theta(s)-\Theta^*\|_2^2 - 2\eta \left\langle \nabla\mathcal{L}_S(\Theta(s)), \Theta(s)-\Theta^* \right\rangle   -2\eta\left\langle\Delta_s,\Theta(s)-\Theta^*\right\rangle+\eta^2\left\|\nabla\mathcal{L}_S(\Theta(s))+\Delta_s\right\|_2^2\nonumber\\
&\le  \|\Theta(s)-\Theta^*\|_2^2  - 2\eta \left\langle \Delta_s, \Theta(s)-\Theta^* \right\rangle + \frac73\eta\mathcal{L}_S(\Theta^*) 
 - \big(\frac53
- 2\eta G_0^2\big) \eta \mathcal{L}_S(\Theta(s))
+ 2\eta^2\|\Delta_s\|_2^2,
\end{align*}
where we have used $\|u+v\|_2^2\le2\|u\|_2^2+2\|v\|_2^2$,  \eqref{eq:local-comparator} and \eqref{eq:self-bounded-full-gradient}. 

Since $\eta\le 1/(32G_0^2) $, we have
\begin{align}\label{eq:master-recursion}
&\|\Theta(s+1)-\Theta^*\|_2^2
+
\frac32\eta\mathcal{L}_S(\Theta(s))
\le \|\Theta(s)-\Theta^*\|_2^2 
+ \frac73\eta\mathcal{L}_S(\Theta^*) - 2\eta
\left\langle \Delta_s, \Theta(s)-\Theta^* \right\rangle
+ 2\eta^2\|\Delta_s\|_2^2.
\end{align}

\bigskip

\noindent\textit{Step 2: Uniform control of the mini-batch fluctuations.}

\smallskip 

Define the event
\begin{equation}\label{eq:f0_bound}
    \mathcal E_{\mathrm{out}} := \Big\{\sup_{\bx\in\X}|f_{\Theta(0)}(\bx)| \le C_{\sigma,b}p\sqrt{\log(16/\delta)}\Big\}.
\end{equation}
Applying Lemma~\ref{lem:f0} with $\delta/16$,  and using $m\gtrsim \max\{pd, \log(32/\delta)\}$, gives $\Pr(\mathcal E_{\mathrm{out}})\ge 1-\delta/8$.
By a union bound,
\[
    \Pr\big(\mathcal E_{\mathrm{init}}(\delta/8)\cap\mathcal E_{\mathrm{out}}\big)\ge 1-\delta/4.
\]
In the remainder of the proof, we work on this event. In the following applications of Lemma~\ref{lem:freedman}, we condition on the training set $S$ and the initialization $\Theta(0)$, restricting to realizations satisfying $\mathcal E_{\mathrm{init}}(\delta/8)\cap\mathcal E_{\mathrm{out}}$. Since $\Theta^*$ depends only on $S$ and $\Theta(0)$, the quantities $\Lambda_{\Theta^*}$ and $H_{\Lambda_{\Theta^*}}$ are fixed under this conditioning, and $G_0$ is deterministic. Consequently, the parameters $\lambda_1$, $\lambda_2$, and $\lambda_\zeta$ chosen below, together with their corresponding increment bounds, are also fixed, and Lemma~\ref{lem:freedman} applies conditionally.

Since $\|\nabla f_{\Theta(s)}(\bx)\|_2 \le G_0$ for all $\bx$, then 
\begin{align*}
|f_{\Theta(s)}(\bx_i)-f_{\Theta(0)}(\bx_i)|
&\le G_0 \|\Theta(s)-\Theta(0)\|_2 
\le 3G_0\Lambda_{\Theta^*}.
\end{align*}
On the event $\mathcal E_{\mathrm{out}}$, this gives
\[
    |f_{\Theta(s)}(\bx_i)| \le C_{\sigma,b}p\sqrt{\log(16/\delta)} + 3G_0\Lambda_{\Theta^*}.
\]
Since $\ell$ is $B'_\ell$-Lipschitz, we further know
\begin{equation}\label{eq:loss-uniform-bound}
0 \le \ell \big( y_i f_{\Theta(s)}(\bx_i)
\big) \le
H_{\Lambda_{\Theta^*}},
\end{equation}
where $H_{\Lambda_{\Theta^*}} = \ell(0) + B'_{\ell}\big(C_{\sigma,b}p\sqrt{\log(16/\delta)} + 3G_0\Lambda_{\Theta^*}\big)$.

If $B=n$, then $\Delta_s=0$ and all the following fluctuation bounds hold trivially. Hence, suppose $B<n$. 
Define $\widetilde{\Delta}_s:=\mathbf{1}_{\mathcal{H}_s}\Delta_s$. 
Since $\mathcal{H}_s$ is $\mathcal{F}_s$-measurable,
Lemma~\ref{lem:gradient-fluctuation} gives $\E_{B_s}\big[\widetilde{\Delta}_s\mid\mathcal{F}_s\big]=0$ 
and
\begin{equation}\label{eq:delta-conditional-variance}
\E_{B_s}\big[\|\widetilde{\Delta}_s\|_2^2\mid\mathcal{F}_s\big]
\le q_B G_0^2 \mathbf{1}_{\mathcal{H}_s} \mathcal{L}_S(\Theta(s)) 
\end{equation}
 with $q_B = \frac{n-B}{B(n-1)}$. 
 
Recall $g_i(s) =\nabla\ell (y_i f_{\Theta(s)}(\bx_i) )$ and $ \bar g(s) =\frac1n\sum_{i=1}^n g_i(s)$. 
Note $\Delta_s
= \frac1B \sum_{i\in B_s}
\big( g_i(s)-\bar g(s) \big)$ and 
$\sum_{i=1}^n\big(g_i(s)-\bar g(s)\big)=0$.
It holds
\[\Delta_s=-\frac1B \sum_{i\notin B_s}
\big(g_i(s)-\bar g(s)\big).
\]
Further, on $\mathcal{H}_s$, we know $\|g_i(s)-\bar g(s)\|_2 \le 2G_0.$ 
Therefore, $\|\Delta_s\|_2\le2G_0\min\big\{
1,\frac{n-B}{B}\big\}=2 r_B G_0$, 
and consequently
\begin{equation}\label{eq:delta_s}
\|\widetilde{\Delta}_s\|_2
\le
2r_BG_0.
\end{equation}

Now, we control the linear fluctuation term $\sum_s \big\langle \widetilde{\Delta}_s, \Theta(s)-\Theta^* \big\rangle$. 
Note $\E_{B_s}\big[\big\langle \widetilde{\Delta}_s, \Theta(s)-\Theta^* \big\rangle \mid\mathcal{F}_s\big] = 0$. 
Moreover, by \eqref{eq:delta-conditional-variance} and the definition of $\mathcal{H}_s$, we know
\begin{align*}
\E_{B_s}\big[\big\langle \widetilde{\Delta}_s, \Theta(s)-\Theta^*\big\rangle^2\mid\mathcal{F}_s\big]
&\le \|\Theta(s)-\Theta^*\|_2^2 \E \big[\|\widetilde{\Delta}_s\|_2^2 \mid \mathcal{F}_s\big] \le 2 q_B G_0^2 \Lambda_{\Theta^*}^2
\mathbf{1}_{\mathcal{H}_s} \mathcal{L}_S(\Theta(s)),
\end{align*}
where in the last inequality we have used \eqref{eq:delta-conditional-variance}. 
In addition, by \eqref{eq:delta_s}, we  have
\[
\big|\big\langle \widetilde{\Delta}_s, \Theta(s)-\Theta^* \big\rangle\big|
\le 2\sqrt{2}\,r_BG_0\Lambda_{\Theta^*}
=:R_1.
\] 
Let $A_k = \sum_{s=0}^k \mathbf{1}_{\mathcal{H}_s} \mathcal{L}_S(\Theta(s)).$ 
The predictable quadratic variation of $\{ \langle \widetilde{\Delta}_s, \Theta(s)-\Theta^*  \rangle\}$ satisfies
\[
V_k = \sum_{s=0}^k \E_{B_s}\big[ \big\langle \widetilde{\Delta}_s, \Theta(s) - \Theta^* \big\rangle^2 \mid \mathcal{F}_s \big]
\le 2 q_B G_0^2\Lambda_{\Theta^*}^2 A_k.
\] 
Applying Lemma~\ref{lem:freedman} with $\lambda_1 = \min\big\{ \frac{1}{ 16 q_B G_0^2 \Lambda_{\Theta^*}^2}, \frac{3}{2R_1} \big\},$
we obtain, with probability at least $1-\delta/8$, simultaneously for all $k<T$,
\begin{align}
&\Big| \sum_{s=0}^k \langle \widetilde{\Delta}_s, \Theta(s)-\Theta^*  \rangle \Big|
\le \frac{\lambda_1}{ 2(1-\lambda_1 R_1/3) } V_k 
+ \frac{\log(16/\delta)}{\lambda_1}  \le \frac18 A_k + 16 \log (\frac{16T}{\delta} ) \left(
q_B G_0^2 \Lambda_{\Theta^*}^2
+ r_B G_0 \Lambda_{\Theta^*}
\right).
\label{eq:linear-fluctuation}
\end{align}
Here we used $\lambda_1 R_1 \le 3/2$ and $\log(16/\delta) \le \log(16T/\delta)$.

We next control the accumulated squared fluctuations. Let 
\[ Y_s :=\|\widetilde{\Delta}_s\|_2^2-\E_{B_s}\big[\|\widetilde{\Delta}_s\|_2^2\mid\mathcal{F}_s\big].
\]
We have $\E_{B_s}[Y_s\mid\mathcal{F}_s] = 0.$ 
By \eqref{eq:delta_s},  $|Y_s| \le 4 r_B^2 G_0^2=:R_2$ 
and
\begin{align*}
\E_{B_s}\big[Y_s^2\mid\mathcal{F}_s\big]
&\le \E_{B_s} \big[ \|\widetilde{\Delta}_s\|_2^4 \mid \mathcal{F}_s \big]
\le 4 r_B^2 G_0^2\, \E_{B_s}\big[ \|\widetilde{\Delta}_s\|_2^2 \mid \mathcal{F}_s\big] \le 4 q_B r_B^2 G_0^4\, \mathbf{1}_{\mathcal{H}_s} \mathcal{L}_S(\Theta(s)).
\end{align*}
Thus,
\[
V_k^Y =\sum_{s=0}^k \E_{B_s}\big[Y_s^2 \mid \mathcal{F}_s \big]
\le 4 q_B r_B^2 G_0^4 A_k.
\]

Applying Lemma~\ref{lem:freedman} with $\lambda_2 = {3}/{2R_2},$ 
we obtain, with probability at least $1-\delta/8$, simultaneously for all $k<T$,
\[
\Big| \sum_{s=0}^k Y_s \Big|
\le \frac32 q_B G_0^2 A_k
+ \frac83 r_B^2 G_0^2 \log (\frac{16T}{\delta} ).
\]
Combining this with \eqref{eq:delta-conditional-variance} and  $ \|\widetilde{\Delta}_s\|_2^2=Y_s +\E_{B_s}\big[\|\widetilde{\Delta}_s\|_2^2\mid\mathcal{F}_s\big]$, 
\begin{align}
\sum_{s=0}^k \|\widetilde{\Delta}_s\|_2^2
&=\sum_{s=0}^k \E_{B_s}\big[ \|\widetilde{\Delta}_s\|_2^2 \mid \mathcal{F}_s \big]
+\sum_{s=0}^k Y_s \le 3 q_B G_0^2 A_k
+3 r_B^2 G_0^2 \log (\frac{16T}{\delta} ).
\label{eq:quadratic-fluctuation}
\end{align}

It remains to control the mini-batch loss itself. Define
\[\zeta_s:=\mathcal{L}_{B_s}(\Theta(s))-\mathcal{L}_S(\Theta(s)) 
\quad \text{ and } \quad 
\widetilde{\zeta}_s:=\mathbf{1}_{\mathcal{H}_s}\zeta_s.
\]
It holds $\E_{B_s} \big[ \widetilde{\zeta}_s \mid \mathcal{F}_s \big]=0.$ 
By \eqref{eq:loss-uniform-bound} and self-boundedness,
\begin{align}
\E_{B_s}\big[\widetilde{\zeta}_s^2\mid\mathcal{F}_s\big]
&\le q_B\frac1n\sum_{i=1}^n\ell\big(y_i f_{\Theta(s)}(\bx_i)\big)^2
\mathbf{1}_{\mathcal{H}_s} \le q_BH_{\Lambda_{\Theta^*}}\mathbf{1}_{\mathcal{H}_s}\mathcal{L}_S(\Theta(s)).
\label{eq:loss-fluctuation-variance}
\end{align}
Furthermore, let $z_i(s):=\ell\big(y_i f_{\Theta(s)}(\bx_i)\big)$ and $ \bar z(s):=\frac1n\sum_{i=1}^n z_i(s)$, 
similarly, we have
\[
\zeta_s= \frac1B\sum_{i\in B_s} \big(z_i(s)-\bar z(s)\big)
= -\frac1B \sum_{i\notin B_s} \big( z_i(s)-\bar z(s) \big).
\]
Since $0\le z_i(s),\bar z(s)\le H_{\Lambda_{\Theta^*}}$ on
$\mathcal{H}_s$, it follows that $|\widetilde{\zeta}_s| \le r_BH_{\Lambda_{\Theta^*}} =:R_\zeta $  and $V_k^\zeta :=\sum_{s=0}^k \E\big[\widetilde{\zeta}_s^2 \mid  \mathcal{F}_s \big] \le q_B H_{\Lambda_{\Theta^*}} A_k$. 
Applying Lemma~\ref{lem:freedman} with $\lambda_\zeta = \min\big\{
\frac{1}{4 q_B H_{\Lambda_{\Theta^*}}}, \frac{3}{2R_\zeta} \big\},$ 
with probability at least $1-\delta/8$,
simultaneously for all $k<T$,
\begin{align}\label{eq:loss-fluctuation}
\Big| \sum_{s=0}^k \widetilde{\zeta}_s \Big|
&\le \frac14 A_k + 4 \log (\frac{16T}{\delta} ) (q_B+r_B) H_{\Lambda_{\Theta^*}}.
\end{align}

Let $\mathcal{E}_{\mathrm{mb}}$ denote the event on which \eqref{eq:linear-fluctuation}, \eqref{eq:quadratic-fluctuation}, and \eqref{eq:loss-fluctuation} hold simultaneously for every $k<T$.
Conditional on
$\mathcal E_{\mathrm{init}}(\delta/8)\cap\mathcal E_{\mathrm{out}}$,
a union bound over the three applications of Freedman's inequality gives
\[ \Pr\big( \mathcal E_{\mathrm{mb}} \,\big|\, \mathcal E_{\mathrm{init}}(\delta/8)\cap\mathcal E_{\mathrm{out}} \big)
\ge 1-\frac{3\delta}{8}. \]

\bigskip

\noindent\textit{Step 3: Cumulative empirical risk control.}

\smallskip 

We now work on $\mathcal{E}_{\mathrm{init}}(\delta/8) \cap \mathcal{E}_{\mathrm{out}} \cap \mathcal{E}_{\mathrm{mb}}$. 
Fix $k<T$ and suppose that $\mathcal{H}_k$ holds.
Then $\mathcal{H}_s$ holds for every $s\le k$, and hence $\widetilde{\Delta}_s=\Delta_s$ for $ s=0,\ldots,k,$ 
and  $A_k = \sum_{s=0}^k \mathcal{L}_S(\Theta(s)).$ 

Summing \eqref{eq:master-recursion} from $s=0$ to $k$ yields
\begin{align}\label{eq:summed-master}
 \|\Theta(k&\,+1) -\Theta^*\|_2^2 + \frac32\eta A_k \le
\Lambda_{\Theta^*}^2
+ \frac73\eta(k+1)\mathcal{L}_S(\Theta^*)   - 2\eta \sum_{s=0}^k \left\langle \Delta_s, \Theta(s)-\Theta^* \right\rangle
+ 2\eta^2 \sum_{s=0}^k \|\Delta_s\|_2^2.
\end{align}

Since $\mathcal{H}_k$ holds, from \eqref{eq:linear-fluctuation} and \eqref{eq:quadratic-fluctuation} we have 
\begin{align*}
& -2\eta \sum_{s=0}^k \left\langle \Delta_s, \Theta(s)-\Theta^* \right\rangle
\le 2\eta \Big| \sum_{s=0}^k \big\langle \widetilde{\Delta}_s,
\Theta(s)-\Theta^* \big\rangle \Big| \le \frac{\eta}{4} A_k
+ 32\eta \log (\frac{16T}{\delta} ) \left( q_B G_0^2 \Lambda_{\Theta^*}^2
+ r_B G_0 \Lambda_{\Theta^*} \right),
\end{align*}
and
\begin{align*}
2\eta^2 \sum_{s=0}^k \|\Delta_s\|_2^2
&= 2\eta^2 \sum_{s=0}^k \|\widetilde{\Delta}_s\|_2^2 \le 6\eta^2 q_B G_0^2 A_k
+ 6 \eta^2 r_B^2 G_0^2 \log (\frac{16T}{\delta} ).
\end{align*}
Substituting these estimates into \eqref{eq:summed-master}, we obtain
\begin{align*}
 \|\Theta(k+1)-\Theta^*\|_2^2 + \frac32\eta A_k 
\le & \, \Lambda_{\Theta^*}^2  +  \frac73\eta(k+1)\mathcal{L}_S(\Theta^*) +  \frac{\eta}{4}A_k + 32 \eta \log (\frac{16T}{\delta} ) \left( q_B G_0^2\Lambda_{\Theta^*}^2
+ r_B G_0\Lambda_{\Theta^*} \right)\\
& 
+ 6 \eta^2 q_B G_0^2 A_k + 6\eta^2 r_B^2 G_0^2 \log (\frac{16T}{\delta} ).
\end{align*}

Since $q_B\le1$ and $\eta\le 1/(24 G_0^2)$,  we have $6\eta^2q_BG_0^2A_k \le \frac{\eta}{4}A_k.$
Therefore, the two terms involving $A_k$ on the right-hand side can be absorbed into the left-hand side, which gives
\begin{align*} 
&\|\Theta(k+1)-\Theta^*\|_2^2 + \eta A_k 
\le \Lambda_{\Theta^*}^2
+ \frac73\eta(k+1)\mathcal{L}_S(\Theta^*)   + 32\eta \log (\frac{16T}{\delta} ) \left( q_B G_0^2 \Lambda_{\Theta^*}^2
+ r_B G_0 \Lambda_{\Theta^*}
+ \eta r_B^2G_0^2 \right). 
\end{align*} 
Recall that $\Phi_{\mathrm{samp}}(\Theta^*) = \frac{32}{T} \log (\frac{16T}{\delta} ) \big( q_B G_0^2\Lambda_{\Theta^*}^2
+ r_B G_0\Lambda_{\Theta^*}
+ \eta r_B^2 G_0^2 \big).$
Hence,  
\begin{align}\label{eq:hp-potential-compact}
 \|\Theta(k+1)-&\, \Theta^*\|_2^2
 + \eta \sum_{s=0}^k \mathcal{L}_S(\Theta(s))  \le \Lambda_{\Theta^*}^2
+ \frac73 \eta(k+1) \mathcal{L}_S(\Theta^*)
+ \eta T \Phi_{\mathrm{samp}}(\Theta^*).
\end{align}

\bigskip

\noindent\textit{Step 4: Closing the trajectory localization.}

\smallskip

We now close the simultaneous induction.
The base case $\mathcal{H}_0$ holds trivially since 
$\|\Theta(0)-\Theta^*\|_2 = \Lambda_{\Theta^*}
\le \sqrt{2}\Lambda_{\Theta^*}$ 
and $\max_{j\in[m]} \|\bc_j(0)-\bc_j(0)\|_2 = 0. $ 
Suppose that $\mathcal{H}_k$ holds for some $k<T$.
Dropping the nonnegative cumulative risk term in \eqref{eq:hp-potential-compact}, we obtain
\[ \|\Theta(k+1)-\Theta^*\|_2^2
\le \Lambda_{\Theta^*}^2
+ \frac73\eta T \mathcal{L}_S(\Theta^*)
+ \eta T\Phi_{\mathrm{samp}}(\Theta^*). \] 
Assume $\eta T \left( \mathcal{L}_S(\Theta^*) + \Phi_{\mathrm{samp}}(\Theta^*) \right)
\le \frac14\Lambda_{\Theta^*}^2$, 
we have $\|\Theta(k+1)-\Theta^*\|_2^2
 \le  \frac{19}{12}\Lambda_{\Theta^*}^2 < 2\Lambda_{\Theta^*}^2.$ 
Hence,
\begin{equation}\label{eq:distance-localized}
\|\Theta(k+1)-\Theta^*\|_2
\le \sqrt{2}\Lambda_{\Theta^*}.
\end{equation}

On $\mathcal{H}_k$, we have $\widetilde{\zeta}_s=\zeta_s$ and $A_k = \sum_{s=0}^k \mathcal{L}_S(\Theta(s)).$ 
Thus, by \eqref{eq:loss-fluctuation}, it holds
\begin{align*}
&\sum_{s=0}^k \mathcal{L}_{B_s}(\Theta(s))
= \sum_{s=0}^k \mathcal{L}_S(\Theta(s)) + \sum_{s=0}^k\zeta_s \le \frac54 \sum_{s=0}^k \mathcal{L}_S(\Theta(s))
+ 4\log (\frac{16T}{\delta} ) (q_B+r_B) H_{\Lambda_{\Theta^*}}.
\end{align*}
Recall $\Phi_{\mathrm{loss}}(\Theta^*) = \frac4T \log (\frac{16T}{\delta} ) (q_B+r_B)H_{\Lambda_{\Theta^*}} $.  
Multiplying the above inequality by $\eta$ and using
\eqref{eq:hp-potential-compact}, we obtain
\begin{align*}
 \eta \!\sum_{s=0}^k \!\!\mathcal{L}_{B_s}\!(\Theta(s)) &\le \!\frac54 \big( \Lambda_{\Theta^*}^2\!\! + \!\frac{\!7\eta T\!}{3} \mathcal{L}_S(\Theta^*)
\!+\! \eta T\Phi_{\mathrm{samp}}(\Theta^*) \big)
\!+\! \eta T\Phi_{\mathrm{loss}}(\Theta^*) \le 3 \left( \Lambda_{\Theta^*}^2
+ \eta T \left( \mathcal{L}_S(\Theta^*)
+ \Phi_{\mathrm{samp}}(\Theta^*) + \Phi_{\mathrm{loss}}(\Theta^*) \right) \right).
\end{align*}
Therefore,
\begin{equation*} 
\eta \sum_{s=0}^k \!\mathcal{L}_{B_s}(\Theta(s))
\le 3 \left( \Lambda_{\Theta^*}^2
\!+ \eta T \left( \mathcal{L}_S(\Theta^*)
+ \Phi_{\mathrm{samp}}(\Theta^*) \!+ \Phi_{\mathrm{loss}}(\Theta^*) \right) \right).
\end{equation*}
Combining the above inequality with Lemma~\ref{lem:update-ca}, we know
\begin{align*}
 &  \max_{j\in[m]} \|\bc_j(k+1)-\bc_j(0)\|_2 \le  \frac{3B_b\sqrt{p} }{\sqrt{m}}
\left( \Lambda_{\Theta^*}^2 + \eta T
\left(\mathcal{L}_S(\Theta^*) + \Phi_{\mathrm{samp}}(\Theta^*) + \Phi_{\mathrm{loss}}(\Theta^*)\right)\right) \le 1,
\end{align*} 
where we have used $m \ge 9 B_b^2 p  (
\Lambda_{\Theta^*}^2 + \eta T  ( \mathcal{L}_S(\Theta^*) +
\Phi_{\mathrm{samp}}(\Theta^*) + \Phi_{\mathrm{loss}}(\Theta^*)  )  )^2$.  

Together with \eqref{eq:distance-localized}, this proves
$\mathcal{H}_{k+1}$ and closes the simultaneous induction.
Consequently, for every $t=0,\ldots,T$,
\[ \|\Theta(t)-\Theta^*\|_2 \le \sqrt{2}\Lambda_{\Theta^*}
\quad   \text{ and } \quad 
\max_{j\in[m]} \|\bc_j(t)-\bc_j(0)\|_2 \le 1. \]
Moreover,
\[ \|\Theta(t)-\Theta(0)\|_2 \le \|\Theta(t)-\Theta^*\|_2
+ \|\Theta^*-\Theta(0)\|_2 
< 3\Lambda_{\Theta^*}. \]

\bigskip

\noindent\textit{Step 5: Optimization bound.}

\smallskip

Taking $k=T-1$ in \eqref{eq:hp-potential-compact}, we obtain
\[ \eta \sum_{s=0}^{T-1} \mathcal{L}_S(\Theta(s))
\le \Lambda_{\Theta^*}^2 + \frac73\eta T\mathcal{L}_S(\Theta^*)
+ \eta T\Phi_{\mathrm{samp}}(\Theta^*). \]
Dividing both sides by $\eta T$ gives
\[ \frac1T \sum_{s=0}^{T-1} \mathcal{L}_S(\Theta(s))
\le \frac{\Lambda_{\Theta^*}^2}{\eta T}
+ \frac73\mathcal{L}_S(\Theta^*)
+ \Phi_{\mathrm{samp}}(\Theta^*). \]

Recall that $\mathfrak{C}_S(\Theta^*) = 2\eta T\mathcal{L}_S(\Theta^*) + \Lambda_{\Theta^*}^2$. 
Since  $\frac{\Lambda_{\Theta^*}^2}{\eta T} + \frac73\mathcal{L}_S(\Theta^*)
\le \frac76 \frac{\mathfrak{C}_S(\Theta^*)}{\eta T}, $ 
we further obtain
\begin{equation*}%\label{eq:final-optimization}
\frac1T \sum_{s=0}^{T-1} \mathcal{L}_S(\Theta(s))
\le \frac76 \frac{\mathfrak{C}_S(\Theta^*)}{\eta T}
+ \Phi_{\mathrm{samp}}(\Theta^*) \le \frac{17}{12} \frac{\mathfrak{C}_S(\Theta^*)}{\eta T},
\end{equation*}
where the last inequality used $ \Phi_{\mathrm{samp}}(\Theta^*) \le \frac{\Lambda_{\Theta^*}^2}{4\eta T} \le \frac{\mathfrak C_S(\Theta^*)}{4\eta T}$ implied by the condition $\eta T\big( \mathcal L_S(\Theta^*)+\Phi_{\mathrm{samp}}(\Theta^*) \big) \le \frac{\Lambda_{\Theta^*}^2}{4}$.

Finally, since $\Pr\big( \mathcal E_{\mathrm{init}}(\delta/8) \cap\mathcal E_{\mathrm{out}} \big) \ge 1-\frac{\delta}{4}$, 
and $\Pr\big( \mathcal E_{\mathrm{mb}} \,\big|\, \mathcal E_{\mathrm{init}}(\delta/8) \cap\mathcal E_{\mathrm{out}} \big) \ge 1-\frac{3\delta}{8}$, 
we obtain
\[ \Pr\big( \mathcal E_{\mathrm{init}}(\delta/8) \cap\mathcal E_{\mathrm{out}} \cap\mathcal E_{\mathrm{mb}} \big) \ge 1-\frac{5\delta}{8}
\ge 1-\delta. \]
Hence, all the results hold simultaneously with probability at least
$1-\delta$ over the initialization and the mini-batch sampling.
The proof is completed.
\end{proof}

To prove Theorem~\ref{thm:opt-ntk}, we first construct a suitable reference point under the NTK separability condition. 
\begin{lemma}\label{lem:ntk-real}
Suppose Assumption~\ref{ass:ntk} holds and let $\ell$ be the logistic loss.  For $\epsilon\in(0,1/2]$, define $\tau_\epsilon = \frac{2}{\gamma}\big(C_{\sigma,b}p\sqrt{\log(16/\delta)} + \log(1/\epsilon)\big)$.  
If $m \ge C_{\sigma,b} \frac{p^3\tau_\epsilon^2}{\gamma^2} \big( \sqrt p+\sqrt{\log(8m/\delta)}+\tau_\epsilon \big)^2,$ 
then, on the event $\mathcal E_{\mathrm{init}}(\delta/8)\cap\mathcal E_{\mathrm{out}}$, there exists $\Theta^\epsilon$ such that $\mathcal L_S(\Theta^\epsilon)\le\epsilon$ and $\|\Theta^\epsilon-\Theta(0)\|_2=\tau_\epsilon$. 
\end{lemma}
\begin{proof}
The construction follows the proof of \cite[Theorem~4.9]{wang2026optimization}, with the network output at initialization now controlled uniformly over $\X$ by Lemma~\ref{lem:f0}. 
Fix a realization of $(S,\Theta(0))$ for which Assumption~\ref{ass:ntk} holds, and let $\Theta_0$ be the corresponding unit separating direction. 
Define $\Theta^\epsilon = \Theta(0) + \tau_\epsilon \Theta_0$. 
Then, $\|\Theta^\epsilon-\Theta(0)\|_2 = \tau_\epsilon$. 

On the event $\mathcal E_{\mathrm{init}}(\delta/8)\cap\mathcal E_{\mathrm{out}}$, \eqref{eq:f0_bound} and the Hessian bound \eqref{eq:nabla^2} hold simultaneously.  
Fix any $i\in[n]$. By Taylor's theorem, there exists $\widetilde\Theta_i$ on the line segment between $\Theta(0)$ and $\Theta^\epsilon$ such that
\begin{align*}
y_i f_{\Theta^\epsilon}(\bx_i)
=&\,  y_i f_{\Theta(0)}(\bx_i)
+ \tau_\epsilon y_i\big\langle \nabla f_{\Theta(0)}(\bx_i),\Theta_0 \big\rangle + \frac{\tau_\epsilon^2}{2} y_i \big\langle \Theta_0, \nabla^2 f_{\widetilde\Theta_i}(\bx_i)\Theta_0 \big\rangle .
\end{align*}
By Assumption~\ref{ass:ntk}, \eqref{eq:f0_bound} and $\|\Theta_0\|_2=1$, we know
\[ y_i f_{\Theta^\epsilon}(\bx_i) \ge -C_{\sigma,b}p\sqrt{\log(16/\delta)} + \tau_\epsilon\gamma - \frac{\tau_\epsilon^2}{2}\|\nabla^2 f_{\widetilde\Theta_i}(\bx_i)\|_2. \]

Since $\widetilde\Theta_i\in[\Theta(0),\Theta^\epsilon]$, we have $\max_{j\in[m]} \|\widetilde \bc_{i,j} - \bc_j(0)\|_2 \le \tau_\epsilon$. 
Hence, by \eqref{eq:nabla^2}, it holds
\[ \|\nabla^2f_{\widetilde\Theta_i}(\bx_i)\|_2
\le \frac{C_{\sigma,b}\, p^{3/2}}{\sqrt m}
\big( \sqrt p + \sqrt{\log(8m/\delta)} + \tau_\epsilon \big). \]
The condition of $m$ therefore guarantees
\[\frac{\tau_\epsilon^2}{2} \|\nabla^2f_{\widetilde\Theta_i}(\bx_i)\|_2
\le \frac{\tau_\epsilon\gamma}{2}. \]
By further noting that $\frac{\tau_\epsilon\gamma}{2} = C_{\sigma,b}p\sqrt{\log(16/\delta)} + \log(1/\epsilon)$, we get
\[
    y_i f_{\Theta^\epsilon}(\bx_i) \ge -C_{\sigma,b}p\sqrt{\log(16/\delta)} + \frac{\tau_\epsilon\gamma}{2} \ge \log(1/\epsilon).
\]
Note the logistic loss satisfies $\ell(u)=\log(1+e^{-u})\le e^{-u}$.  
Then $\ell\big(y_i f_{\Theta^\epsilon}(\bx_i)\big) \le \epsilon $. 
This inequality holds for every $i\in[n]$, and hence $\mathcal L_S(\Theta^\epsilon)\le\epsilon$.  
This completes the proof.
\end{proof}

Based on Lemma~\ref{lem:ntk-real}, we give the proof of Theorem~\ref{thm:opt-ntk} as follows. 
\begin{proof}[Proof of Theorem~\ref{thm:opt-ntk}]
Throughout the proof we work on the event $\mathcal E_{\mathrm{init}}(\delta/8)\cap\mathcal E_{\mathrm{out}}$, on which Lemma~\ref{lem:ntk-real} applies and on which the conditions of Theorem~\ref{thm:opt-error} are verified below. 

We first apply Lemma~\ref{lem:ntk-real} with $\epsilon=1/T$, which yields a reference point $\bar\Theta_T$ with $\mathcal L_S(\bar\Theta_T)\le 1/T$ and $\Lambda_{\bar\Theta_T}=\tau_T=\widetilde{\mathcal O}(\gamma^{-1})$. 
We then verify the conditions of Theorem~\ref{thm:opt-error} with $\Theta^*=\bar\Theta_T$. 
We begin with the condition involving $\Phi_{\mathrm{samp}}(\bar\Theta_T)$. By its definition, 
\[ T\Phi_{\mathrm{samp}}(\bar\Theta_T) = 32\log ( {16T}/{\delta} )
\left( q_BG_0^2\tau_T^2 +r_BG_0\tau_T +\eta r_B^2G_0^2 \right). \]
Hence, 
\begin{align*}
 \eta T\big(
\mathcal L_S(\bar\Theta_T)&\, +\Phi_{\mathrm{samp}}(\bar\Theta_T)
\big) \le \tau_T^2\Big( \frac{\eta}{\tau_T^2}
+ 32\eta\log\big(\frac{16T}{\delta}\big) \big( q_B G_0^2 +\frac{r_BG_0}{\tau_T} +\frac{\eta r_B^2G_0^2}{\tau_T^2} \big) \Big)
\le \frac{\tau_T^2}{4} = \frac{\Lambda_{\bar\Theta_T}^2}{4}.
\end{align*}

We next verify the width condition \eqref{eq:con-m-1}.
The first two terms, $pd$ and $\log(m/\delta)$, are directly controlled by the stated condition on $m$. For the third term, using $\Lambda_{\bar\Theta_T}=\tau_T$ gives
\begin{align*}
&p^3\tau_T^4 \Big( \!\sqrt p\!+\!\sqrt{\log\!\big(\frac{8m}{\delta}\big)}\!+\!3\tau_T \Big)^2 \!\!\lesssim\!
\frac{\log\!\big(\!\frac{m}{\delta}\!\big)
\big(\! \log^6 (T)\!+\!\log^3\!\big(\!\frac{n}{\delta}\!\big) \!\big)}{\gamma^6},
\end{align*}
where the dependence on $p$ is suppressed. 
Thus, this term is controlled by the stated width condition. 
The same width condition also dominates the width requirement in
Lemma~\ref{lem:ntk-real}.

For the last term in \eqref{eq:con-m-1}, first note that $H_{\tau_T} = \widetilde{\mathcal O}(1+\tau_T)$, 
hence
\[ T\Phi_{\mathrm{loss}}(\bar\Theta_T)
= \widetilde{\mathcal O}\left( (q_B+r_B)(1+\tau_T) \right)
= \widetilde{\mathcal O}(\tau_T), \]
where we used $q_B,r_B\le1$ and $\tau_T\gtrsim1$. 
Together with the condition established above and $\eta\lesssim1$, this yields
\begin{align*}
&\tau_T^2 +\eta T\left( \mathcal L_S(\bar\Theta_T) +\Phi_{\mathrm{samp}}(\bar\Theta_T)
+\Phi_{\mathrm{loss}}(\bar\Theta_T) \right) =
\widetilde{\mathcal O}(\tau_T^2).
\end{align*}
Therefore, the last term in \eqref{eq:con-m-1} is $\widetilde{\mathcal O}(\tau_T^4) = \widetilde{\mathcal O}(\gamma^{-4})$, 
which is dominated by the stated $\widetilde{\mathcal O}(\gamma^{-6})$ width requirement.
Consequently, all the conditions of Theorem~\ref{thm:opt-error} are satisfied.

Finally, note $\mathfrak C_S(\bar\Theta_T) = 2\eta T\mathcal L_S(\bar\Theta_T)+\tau_T^2 \le 2\eta+\tau_T^2 \lesssim \tau_T^2.$ 
Theorem~\ref{thm:opt-error} with  $\tau_T=\widetilde{\mathcal O}(\gamma^{-1})$ gives $\frac1T\sum_{t=0}^{T-1}\mathcal L_S(\Theta(t)) =\widetilde{\O}\big(  \frac{1}{\gamma^2\eta T}  \big)$.  
This completes the proof. 
\end{proof}

\begin{proof}[Proof of Corollary~\ref{cor:opt-ntk-extreme}]
\noindent\textbf{Part (a).} When $B=n$, we have $q_B=r_B=0$, and the rate follows directly from Theorem~\ref{thm:opt-ntk}. It remains to show that the empirical risk is non-increasing along the full-batch GD iterates. The proof of Theorem~\ref{thm:opt-ntk} applies Theorem~\ref{thm:opt-error}, which guarantees that $\max_{j\in[m]}\|\bc_j(t)-\bc_j(0)\|_2\le1$ for all $t\le T$ on the same high-probability event. This bound also holds along every segment $[\Theta(t),\Theta(t+1)]$. By Proposition~\ref{pro:smooth}, $\mathcal L_S$ is therefore $C_{\sigma,b}p^2(p+1)$-smooth along these segments. Since $\eta$ is smaller than the inverse of this constant, $\mathcal L_S(\Theta(t+1))\le\mathcal L_S(\Theta(t))$ for all $t<T$, and hence $\mathcal L_S(\Theta(T))\le\frac1T\sum_{t=0}^{T-1}\mathcal L_S(\Theta(t))$.

\noindent\textbf{Part (b).}
For $B=1$, we have $q_B=r_B=1$. Substituting these values into Theorem~\ref{thm:opt-ntk} gives $ \frac1T\sum_{t=0}^{T-1}\mathcal L_S(\Theta(t)) =\widetilde{\O}\big( \frac{1}{\gamma^2\eta T} \big)$, 
which proves the second claim.
\end{proof}

\subsection{Proofs of Generalization Guarantees}\label{sec:appe-gen}
Our generalization analysis is based on algorithmic stability.
We compare the training trajectories on neighboring datasets under a common coupling of the initialization and mini-batch sampling, and control their deviation using the local curvature properties established above.

\begin{definition}[On-average argument stability \cite{lei2020fine}]\label{def:stability}
Let $S=\{z_1,\ldots,z_n\}$ and $\widetilde{S}=\{z'_1,\ldots,z'_n\}$ be drawn independently from $\mathcal{P}^n$. For any $i\in[n]$, define $S^{i}=\{ z_1,\ldots,z_{i-1},z_i', z_{i+1},\ldots,z_n\}$.
Let $\mathcal{A}(S)$ and $\mathcal{A}(S^{i})$ be produced by a randomized algorithm $\mathcal{A}$ based on $S$ and $S^{i}$, respectively. We say $\A$ is on-average argument $\epsilon$-stable if \[\E_{S,\widetilde{S},\A}\Big[\frac{1}{n}\sum_{i=1}^n\|\A(S)-\A(S^{i})\|_2 \Big] \le \epsilon .\]
\end{definition}
The randomness of $\A$ consists of the Gaussian initialization $\Theta(0)$ and the mini-batch sequence $\mathcal B=(B_0,\ldots,B_{T-1})$. 
In our analysis we condition on $\Theta(0)$ and take expectations only over $S$, $\widetilde S$ and $\mathcal B$, so that the resulting bounds hold with high probability over the draw of $\Theta(0)$.

Let $\{\Theta(t)\}_{t=0}^T$ and $\{\Theta^i(t)\}_{t=0}^T$ denote the mini-batch gradient trajectories trained on $S$ and $S^i$, respectively, using the same initialization and the same sequence of mini-batches.
The standard connection between on-average argument stability and the generalization gap \cite{lei2020fine} requires the loss to be globally Lipschitz in the parameters, which does not hold here since the gradient bound in Lemma~\ref{lem:hessian} depends on $R_{\bc}$.  
We therefore establish a localized counterpart in Theorem~\ref{thm:generalization}.
Our stability analysis requires the following local expansiveness lemma.  
\begin{lemma}[Local expansiveness]\label{lem:expansiveness}
Let $G:\R^D\to\R$ be twice differentiable, and let $\Theta_1,\Theta_2\in\R^D$. 
For $\alpha\in[0,1]$, define $\Theta_\alpha = \alpha\Theta_1+(1-\alpha)\Theta_2$. 
Suppose that $\eta \max_{\alpha\in[0,1]} \lambda_{\max} \big( \nabla^2G(\Theta_\alpha) \big) \le 1.$ 
Then,
\begin{align*}
 \| \Theta_1-\eta\nabla G(\Theta_1) - \Theta_2+\eta\nabla G(\Theta_2) \|_2 \le \big( 1 - \eta \min_{\alpha\in[0,1]}
\lambda_{\min} \big( \nabla^2G(\Theta_\alpha) \big) \big)
\|\Theta_1-\Theta_2\|_2.
\end{align*}
\end{lemma}

\begin{proof}
By the fundamental theorem of calculus, we have
\begin{align*}
&\Theta_1-\eta\nabla G(\Theta_1) - \Theta_2+\eta\nabla G(\Theta_2) = \int_0^1 \left( \mathbf{I}-\eta\nabla^2G(\Theta_\alpha) \right) (\Theta_1-\Theta_2) \,d\alpha.
\end{align*}
Hence,
\begin{align*}
&\left\| \Theta_1-\eta\nabla G(\Theta_1) - \Theta_2+\eta\nabla G(\Theta_2) \right\|_2 \le \max_{\alpha\in[0,1]} \left\| \mathbf{I}-\eta\nabla^2G(\Theta_\alpha) \right\|_2
\|\Theta_1-\Theta_2\|_2.
\end{align*}
Since  $\eta \max_{\alpha\in[0,1]} \lambda_{\max}
\big( \nabla^2 G(\Theta_\alpha) \big) \le 1,$  it holds $ \| \mathbf{I}-\eta\nabla^2G(\Theta_\alpha)  \|_2
\le 1-\eta \lambda_{\min}
\big( \nabla^2G(\Theta_\alpha) \big).$ 
Taking the maximum over $\alpha\in[0,1]$ yields
\[ \max_{\alpha\in[0,1]}\left\| \mathbf{I}-\eta\nabla^2G(\Theta_\alpha) \right\|_2
\le 1 - \eta \min_{\alpha\in[0,1]}
\lambda_{\min} \big( \nabla^2G(\Theta_\alpha) \big). \]
Combining the above two inequalities proves the lemma.
\end{proof}

Let $\Theta_S^*$ and $\Theta_{S^i}^*$ be reference points satisfying the conditions of Theorem~\ref{thm:opt-error} for the trajectories trained on $S$ and $S^i$, respectively, and define 
$\Lambda_S =\|\Theta_S^*-\Theta(0)\|_2$ and $\Lambda_{S^i} =\|\Theta_{S^i}^*-\Theta(0)\|_2$. 
The event $\mathcal E_{\mathrm{out}}$ is common to $S$ and all neighboring datasets because its defining bound holds uniformly over $\X$. 
Define
\begin{align*}
\mathcal E_S :=\, &\mathcal E_{\mathrm{init}}(\rho/8)\cap\mathcal E_{\mathrm{out}}
\cap \Big\{ \max_{j\in[m]}\|\bc_j(t)-\bc_j(0)\|_2\le1,\ \|\Theta(t)-\Theta_S^*\|_2\le\sqrt2\Lambda_S,\ \|\Theta(t)-\Theta(0)\|_2\le3\Lambda_S,\ \forall\, t=0,\ldots,T \Big\}\\
&\cap \Big\{ \eta\sum_{t=0}^{T-1}\mathcal L_{B_t}(\Theta(t))
\le 3\big( \Lambda_S^2 +\eta T( \mathcal L_S(\Theta_S^*)
+\Phi_{\mathrm{samp}}(\Theta_S^*) +\Phi_{\mathrm{loss}}(\Theta_S^*) ) \big) \Big\}
\cap \Big\{\frac{1}{T}\sum_{t=0}^{T-1}\mathcal L_S(\Theta(t))\le \frac{17\mathfrak{C}_S(\Theta_S^*)}{12\eta T}\Big\}.
\end{align*}
Define $\mathcal E_{S^i}$ analogously for the trajectory $\{\Theta^i(t)\}_{t=0}^T$, with $\Theta_S^*$ replaced by $\Theta_{S^i}^*$.
Fix an initialization in $\mathcal E_{\mathrm{init}}(\rho/8)\cap\mathcal E_{\mathrm{out}}$, and suppose that the reference points satisfy the required conditions for almost every draw of $S,\widetilde S$.
For each such pair of datasets, the three applications of Freedman's inequality in the optimization proof give conditional failure probability at most $3\rho/8$ over the mini-batch sampling.
Taking expectation over $S,\widetilde S$ therefore gives
\[
    \Pr_{S,\widetilde S,\mathcal B}\big(\mathcal E_S\mid\Theta(0)\big)\ge 1-\rho
    \quad\text{and}\quad
    \Pr_{S,\widetilde S,\mathcal B}\big(\mathcal E_{S^i}\mid\Theta(0)\big)\ge 1-\rho.
\]
Let $\mathcal G_i:=\mathcal E_S\cap\mathcal E_{S^i}$.
Then, for every fixed $i\in[n]$, a union bound gives $ \Pr_{S,\widetilde S,\mathcal B}\big(\mathcal G_i^c\mid\Theta(0)\big)\le 2\rho$. 
We give the stability bound for mini-batch SGD as follows. 
\begin{lemma}[Stability of mini-batch SGD]\label{lem:stability}
Fix $i\in[n]$. Let $\{\Theta(t)\}_{t=0}^T$ and $\{\Theta^{i}(t)\}_{t=0}^T$ be the mini-batch SGD trajectories trained on $S$ and $S^{i}$, respectively, using the same initialization $\Theta(0)$ and the same sequence of mini-batches $\{B_t\}_{t=0}^{T-1}$.
Suppose that the conditions of Theorem~\ref{thm:opt-error} hold for the trajectory trained on $S$ with  $\Theta_S^*$ and for the trajectory trained on $S^i$ with $\Theta_{S^i}^*$.
Further, assume
\begin{align*}
    m \ge &\, C c_{\mathrm{stab}}^2
\Big( \Lambda_S^2+\Lambda_{S^i}^2 +\eta T\big( \mathcal L_S(\Theta_S^*)
+\mathcal L_{S^i}(\Theta_{S^i}^*)
+\Phi_{\mathrm{samp}}(\Theta_S^*)  +\Phi_{\mathrm{loss}}(\Theta_S^*)
+\Phi_{\mathrm{samp}}(\Theta_{S^i}^*) +\Phi_{\mathrm{loss}}(\Theta_{S^i}^*) \big) \Big)^2,
\end{align*}
where $C>0$ is a sufficiently large absolute constant.
Then, on the event $\mathcal G_i:=\mathcal E_S\cap\mathcal E_{S^i}$, for every $k<T$,
\begin{align*}
\|\Theta(k&\, +1) -\Theta^{i}(k+1)\|_2
\le 
\frac{e\eta G_0}{B}
\sum_{t=0}^k \mathbf 1_{\{i\in B_t\}}
\Big(
\ell\big(y_i f_{\Theta(t)}(\bx_i)\big)
+\ell\big(y_i' f_{\Theta^{i}(t)}(\bx_i')\big) \Big).
\end{align*}
\end{lemma}
\begin{proof}
Fix $i\in[n]$. For each $t$, define $\mathcal{L}_{B_t}^{-i}(\Theta) := \frac1B
\sum_{\substack{j\in B_t, j\neq i}} \ell\big(y_jf_\Theta(\bx_j)\big)$. 
Then, 
\begin{align*}
\Theta(t\!+\!1)\!=&
\Theta(t)\!-\!\eta\nabla\!\mathcal{L}_{B_t}^{-i}(\Theta(t))
\!-\!\frac{\!\eta\mathbf{1}_{\{i\in B_t\}}}{B}
\nabla\ell\big(y_i f_{\Theta(t)}(\bx_i) \big),\\
\Theta^i(t\!+\!1)
\!=&
\Theta^i(t)\!-\!\eta\nabla\!\mathcal{L}_{B_t}^{-i}(\Theta^i(t))
\!-\!\frac{\!\eta \mathbf{1}_{\{\!i\in B_t\!\}}}{B}
\nabla\ell\big(y_i'f_{\Theta^i(t)}(\bx_i') \big).
\end{align*}
Therefore,
\begin{align}\label{eq:stab-one-step}
\|\Theta(t+1)-\Theta^i(t+1)\|_2 
&  \le   \big\|
\Theta(t)-\eta\nabla\mathcal{L}_{B_t}^{-i}(\Theta(t))
-\Theta^i(t)+\eta\nabla\mathcal{L}_{B_t}^{-i}(\Theta^i(t)) \big\|_2 \nonumber\\
& \quad  +  \frac{  \eta\mathbf{1}_{\{ i\in B_t \}}}{B}
\big( \|\nabla\ell(y_i f_{\Theta(t)}  (\bx_i)  )\|_2
 + \|\nabla\ell(y_i' f_{\Theta^i(t)}  (\bx_i')  )\|_2 \big).
\end{align}

We control the first term in \eqref{eq:stab-one-step}.
On $\mathcal G_i$, for every $t\le T$, it holds that  $ \max_{j\in[m]}
\left\{ \|\bc_j(t)-\bc_j(0)\|_2,
\|\bc_j^i(t)-\bc_j(0)\|_2 \right\} \le 1.$  
The same bound holds along the line segment joining $\Theta(t)$ and $\Theta^i(t)$. Hence, Proposition~\ref{pro:smooth} gives, for every $\alpha\in[0,1]$,
\begin{align}\label{eq:stab-lambda-min}
&\lambda_{\min}
\left( \nabla^2\mathcal{L}_{B_t}^{-i}
\big( \alpha\Theta(t)+(1-\alpha)\Theta^i(t)\big)\right) \ge -\frac{c_{\mathrm{stab}}}{\sqrt m} \mathcal{L}_{B_t}^{-i}
\big( \alpha\Theta(t)+(1-\alpha)\Theta^i(t) \big).
\end{align}
Moreover, by the upper curvature bound in
Proposition~\ref{pro:smooth} and the step size condition of
Theorem~\ref{thm:opt-error},
\begin{equation}\label{eq:stab-lambda-max}
\eta\max_{\alpha\in[0,1]} \lambda_{\max}
\left( \nabla^2\mathcal{L}_{B_t}^{-i}
\big( \alpha\Theta(t)+(1-\alpha)\Theta^i(t) \big) \right) \le 1.
\end{equation}

On $\mathcal G_i$, the localization bounds for the two trajectories give
\begin{align*}
\|\Theta(t)-\Theta^i(t)\|_2
&\le \|\Theta(t)-\Theta(0)\|_2 + \|\Theta^i(t)-\Theta(0)\|_2 \le 3(\Lambda_S+\Lambda_{S^i}).
\end{align*}
Note $(\Lambda_S+\Lambda_{S^i})^2 \le 2(\Lambda_S^2+\Lambda_{S^i}^2)$. 
The width condition of the lemma ensures
\[ \frac{c_{\mathrm{stab}}}{\sqrt m} \|\Theta(t)-\Theta^i(t)\|_2^2
\le \frac12. \]
Thus, Lemma~\ref{lem:quasi-convexity} is applicable to $\mathcal{L}_{B_t}^{-i}$ and yields
\begin{align}\label{eq:stab-quasi}
&\max_{\alpha\in[0,1]}
\mathcal{L}_{B_t}^{-i}
\big( \alpha\Theta(t)+(1-\alpha)\Theta^i(t) \big)  \le \frac43
\left( \mathcal{L}_{B_t}(\Theta(t)) + \mathcal{L}_{B_t}^{i}(\Theta^i(t)) \right),
\end{align}
where $\mathcal{L}_{B_t}^{i}$ denotes the mini-batch loss evaluated on $S^i$.

Combining Lemma~\ref{lem:expansiveness}, \eqref{eq:stab-lambda-min}, \eqref{eq:stab-lambda-max}, and \eqref{eq:stab-quasi}, we obtain
\begin{align*}
&\big\| \Theta(t)-\eta\nabla\mathcal{L}_{B_t}^{-i}(\Theta(t))
-\Theta^i(t)+\eta\nabla\mathcal{L}_{B_t}^{-i}(\Theta^i(t)) \big\|_2 \le \Big( 1\!+\!\frac{4\eta c_{\mathrm{stab}}}{3\sqrt m}
\big( \mathcal{L}_{B_t}(\Theta(t))  +  \mathcal{L}_{B_t}^{i}(\Theta^i(t)) \big) \Big)
\|\Theta(t)-\Theta^i(t)\|_2.
\end{align*}

On the other hand, on $\mathcal G_i$, by the self-boundedness of $\ell$ and Lemma~\ref{lem:hessian}, we know
\[ \|\nabla\ell(y_i f_{\Theta(t)}(\bx_i))\|_2
\le G_0\ell(y_i f_{\Theta(t)}(\bx_i)), \]
and similarly,
\[ \|\nabla\ell(y_i'f_{\Theta^i(t)}(\bx_i'))\|_2
\le G_0\ell(y_i'f_{\Theta^i(t)}(\bx_i')). \]
Substituting these bounds into \eqref{eq:stab-one-step} gives
\begin{align*} 
 \|\Theta(t+1)-\Theta^i(t+1)\|_2 
&\le  \Big( 1 + \frac{4\eta c_{\mathrm{stab}}}{3\sqrt m} \big( \mathcal{L}_{B_t}(\Theta(t)) + \mathcal{L}_{B_t}^{i}(\Theta^i(t)) \big) \Big) \|\Theta(t) - \Theta^i(t)\|_2 \nonumber\\
&\quad+\frac{\eta G_0}{B}\mathbf{1}_{\{i\in B_t\}}
\Big( \ell(y_if_{\Theta(t)}(\bx_i)) +\ell(y_i'f_{\Theta^i(t)}(\bx_i')) \Big).
\end{align*}
Since $\Theta(0)=\Theta^i(0)$, recursively applying the above inequality and using $1+x\le e^x$ yields, for every $k<T$, it holds
\begin{align}\label{eq:stab-unroll}
 \|\Theta(k+1)-\Theta^i(k+1)\|_2  
&\le \frac{\eta G_0}{B} \sum_{t=0}^k \mathbf{1}_{\{i\in B_t\}}
\Big( \ell(y_if_{\Theta(t)}(\bx_i)) +\ell(y_i'f_{\Theta^i(t)}(\bx_i')) \Big) \nonumber\\
&\quad\times \exp\Big( \frac{4\eta c_{\mathrm{stab}}}{3\sqrt m} 
\sum_{s=t+1}^k  \big( \mathcal{L}_{B_s}(\Theta(s))
+\mathcal{L}_{B_s}^{i}(\Theta^i(s)) \big) \Big).
\end{align}
It remains to control the exponential factor.
On $\mathcal G_i$, the definitions of $\mathcal E_S$ and $\mathcal E_{S^i}$ imply
\begin{align*}
 \eta   \sum_{s=0}^{T-1}  
\big(  \mathcal{L}_{B_s}(\Theta(s))   + \mathcal{L}_{B_s}^{i} (\Theta^i(s)) \big)   \le    3\Big( &\,\Lambda_S^2 + \Lambda_{S^i}^2   + \eta T\big( \mathcal L_S(\Theta_S^*) +\mathcal L_{S^i}(\Theta_{S^i}^*) \\ & +\Phi_{\mathrm{samp}}(\Theta_S^*) +\Phi_{\mathrm{loss}}(\Theta_S^*) +\Phi_{\mathrm{samp}}(\Theta_{S^i}^*) +\Phi_{\mathrm{loss}}(\Theta_{S^i}^*) \big) \Big).
\end{align*}
Therefore, the width condition of the lemma implies
\begin{align*}
&\frac{4\eta c_{\mathrm{stab}}}{3\sqrt m}
\sum_{s=0}^{T-1} \left( \mathcal{L}_{B_s}(\Theta(s)) + \mathcal{L}_{B_s}^{i}(\Theta^i(s)) \right) \le 1.
\end{align*}
Hence, for every $k<T$,
\begin{align*}
 \|\Theta(k +1)-\Theta^i(k+1)\|_2\le  \frac{e\eta G_0}{B} \sum_{t=0}^k \mathbf 1_{\{i\in B_t\}}
\Big( \ell\big(y_if_{\Theta(t)}(\bx_i)\big)  +\ell\big(y_i'f_{\Theta^i(t)}(\bx_i')\big) \Big),
\end{align*}
which completes the proof.
\end{proof}

We next translate the stability bound into an expected generalization error bound. 
Since Lemma~\ref{lem:stability} holds on the high-probability event $\mathcal G_i$, we control the contributions from $\mathcal G_i$ and $\mathcal G_i^c$ separately. Recall that \[\varepsilon_0 = \min\big\{1,\big[\eta T\big(1+\ell(0)+\sqrt{mp}+\eta T\big)\big]^{-1}\big\} \quad \text{ and }   \rho = \delta\varepsilon_0/4.\]
In the following theorem, $G_0$, $H_{\Lambda_{\Theta^*}}$, $\Phi_{\mathrm{samp}}$, $\Phi_{\mathrm{loss}}$ and the events $\mathcal E_{\mathrm{init}}$, $\mathcal E_{\mathrm{out}}$, $\mathcal E_S$, $\mathcal E_{S^i}$, $\mathcal G_i$ are evaluated with $\delta$ replaced by $\rho$.
\begin{theorem}[Generalization gap via algorithmic stability] \label{thm:generalization}
Let $\delta\in(0,1)$ and assume that $m\gtrsim\max\{pd,\log(m/\rho)\}$.
Suppose that, for every initialization in $\mathcal E_{\mathrm{init}}(\rho/8)\cap\mathcal E_{\mathrm{out}}$ and almost all draws of $S,\widetilde S\sim\mathcal P^n$, there exist reference points $\Theta_S^*$ and $\{\Theta_{S^i}^*\}_{i=1}^n$ such that the conditions of Lemma~\ref{lem:stability} are satisfied for every $i\in[n]$ with failure probability $\rho$.
Then, with probability at least $1-\delta$ over the initialization, for every $k<T$,
\begin{align*}
\E_{S,\mathcal B}\left[\mathcal L(\Theta(k+1))-\mathcal L_S(\Theta(k+1))\right] = \O\Big(\frac{\eta}{n}\sum_{t=0}^k\E_{S,\mathcal B}\left[\mathcal L_S(\Theta(t))\right]+\frac{1}{\eta T}\Big).
\end{align*}
\end{theorem}
\begin{proof} 
We construct the events $\mathcal E_S$, $\mathcal E_{S^i}$ and $\mathcal G_i$ with failure probability $\rho$.
By Gaussian tail bound, it holds that 
\begin{equation}\label{eq:prob-c}
\Pr_{\Theta(0)}\Big(\|\bc(0)\|_2>\sqrt{mp}+\sqrt{2\log(2/\delta)}\Big)\le {\delta}/{2}.
\end{equation}
Define the event $\mathcal E_0 := \mathcal E_{\mathrm{init}}(\rho/8)\cap\mathcal E_{\mathrm{out}}\cap\big\{\|\bc(0)\|_2\le\sqrt{mp}+\sqrt{2\log(2/\delta)}\big\}$. 
Since $\Pr_{\Theta(0)}(\mathcal E_{\mathrm{init}}(\rho/8)\cap\mathcal E_{\mathrm{out}})\ge1-\rho/4$, a union bound gives $\Pr_{\Theta(0)}(\mathcal E_0)\ge1-\rho/4-\delta/2\ge1-\delta$.
For every fixed initialization in $\mathcal E_0$, the conditional failure bounds for $\mathcal E_S$ and $\mathcal E_{S^i}$ imply $\frac1n\sum_{i=1}^n\Pr_{S,\widetilde S,\mathcal B}\big(\mathcal G_i^c\mid\Theta(0)\big)\le2\rho\le\varepsilon_0$. 
In the remainder of the proof, fix an initialization in $\mathcal E_0$, and let all expectations be over $S,\widetilde S$ and the mini-batch sampling unless otherwise specified.

Since $z_i'$ is independent of $S$, for every $i\in[n]$,
\[ \E_{S,\mathcal B}
\big[ \mathcal L(\Theta(k+1)) \big] = \E_{S,\widetilde S,\mathcal B}
\big[ \ell\big( y_i' f_{\Theta(k+1)}(\bx_i') \big) \big]. \]
Further, since $S^i$ has the same distribution as $S$ and the algorithm uses the same sampling rule on both datasets,
\[ \E_{S,\mathcal B}
\big[ \ell\big( y_i f_{\Theta(k+1)}(\bx_i) \big) \big]
= \E_{S,\widetilde S,\mathcal B}
\big[ \ell\big( y_i'f_{\Theta^i(k+1)}(\bx_i') \big) \big]. \]
The above two observations imply
\begin{align}\label{eq:ghost-identity}
&\E_{S,\mathcal B}
\left[ \mathcal L(\Theta(k+1)) - \mathcal L_S(\Theta(k+1)) \right]  =  \frac1n \sum_{i=1}^n  
\E_{S,\widetilde S,\mathcal B}
\Big[ \ell\big( y_i' f_{\Theta(k+1)}(\bx_i')   \big)
  -   \ell\big( y_i'f_{\Theta^i(k+1)}(\bx_i')   \big) \Big].
\end{align}
We bound each term on the right-hand side of \eqref{eq:ghost-identity} by decomposing according to $\mathcal G_i$. On $\mathcal G_i$, the local stability estimate from Lemma~\ref{lem:stability} is available, while on $\mathcal G_i^c$ we use a crude deterministic bound.

We first control the contribution on $\mathcal G_i$.
On this event, both $\Theta(k+1)$ and $\Theta^i(k+1)$ satisfy the localization bounds. Hence, every point on the line segment joining them satisfies $\max_{j\in[m]} \|\bc_j-\bc_j(0)\|_2 \le 1$. 
By Lemma~\ref{lem:hessian} and $|\ell'|\le B_\ell'$, we have $\left| \ell\big( y_i'f_{\Theta(k+1)}(\bx_i') \big) - \ell\big( y_i'f_{\Theta^i(k+1)}(\bx_i') \big) \right|  \le B_\ell'G_0 \|\Theta(k+1)-\Theta^i(k+1)\|_2$. 
Using Lemma~\ref{lem:stability}, we obtain
\begin{align*} 
&\frac1n\sum_{i=1}^n
\E\Big[ \left|
\ell\big( y_i' f_{\Theta(k+1)}(\bx_i') \big)
- \ell\big( y_i' f_{\Theta^i(k+1)}(\bx_i') \big) \right|
\mathbf 1_{\mathcal G_i} \Big]  \le  \frac{e\eta B_\ell'G_0^2}{nB}
 \sum_{t=0}^k \sum_{i=1}^n \E\Big[ \mathbf 1_{\{ i\in B_t \}}
\big( \ell\big( y_i f_{\Theta(t)}(\bx_i)  \big)
 +  \ell\big( y_i'f_{\Theta^i(t)}(\bx_i') \big)  \big)\Big].
\end{align*}

At iteration $t$, both $\Theta(t)$ and $\Theta^i(t)$ depend only on the initialization and the mini-batches sampled before $B_t$.
Since $B_t$ is sampled independently and uniformly among all mini-batches of size $B$,
\[ \E\Big[ \frac1B\mathbf 1_{\{i\in B_t\}}
\,\big|\, S,\widetilde S,\Theta(t),\Theta^i(t) \Big]
= \frac1n. \]
It follows that
\[ \frac1{nB}\sum_{i=1}^n
\E\left[ \mathbf 1_{\{i\in B_t\}} \ell\big( y_i f_{\Theta(t)}(\bx_i) \big) \right]
= \frac1n \E_{S,\mathcal B}
\big[ \mathcal L_S(\Theta(t)) \big]. \]
Using in addition the symmetry between $z_i$ and $z_i'$, it holds that
\[ \frac1{nB}\sum_{i=1}^n
\E\left[ \mathbf 1_{\{i\in B_t\}} \ell\big( y_i' f_{\Theta^i(t)}(\bx_i') \big) \right]
= \frac1n \E_{S,\mathcal B} \big[ \mathcal L_S(\Theta(t)) \big]. \]
Therefore,
\begin{align}\label{eq:gen-good}
&\frac1n\sum_{i=1}^n
\E\Big[ \left| \ell\big( y_i' f_{\Theta(k+1)}(\bx_i') \big)
- \ell\big( y_i'f_{\Theta^i(k+1)}(\bx_i') \big) \right|
\mathbf 1_{\mathcal G_i} \Big] \le \frac{2e\eta B_\ell'G_0^2}{n} \sum_{t=0}^k \E_{S,\mathcal B} \big[ \mathcal L_S(\Theta(t)) \big].
\end{align}

We next control the contribution on $\mathcal G_i^c$.
For every $\Theta$ and every mini-batch $B_t$, it holds $\|\nabla_{\bc}\mathcal L_{B_t}(\Theta)\|_2 \le B_\ell'B_b\sqrt p$.  According to the update rule of $\bc$, we have
\begin{align*}
\|\bc(t)\|_2
&\le \|\bc(0)\|_2 + \eta\sum_{s=0}^{t-1} \|\nabla_{\bc}\mathcal L_{B_s}(\Theta(s))\|_2 \le \|\bc(0)\|_2 + \eta T B_\ell'B_b\sqrt p.
\end{align*}
The same bound also holds for $\bc^i(t)$. Moreover, by the definition of $f_\Theta$, it holds
\begin{align*}
|f_\Theta(\bx)|
&\le \frac{B_b\sqrt p}{\sqrt m}
\sum_{j=1}^m \|\bc_j\|_2 \le B_b\sqrt p\,\|\bc\|_2,
\end{align*}
where the last inequality follows from Cauchy--Schwarz inequality.
Thus, using $|\ell'|\le B_\ell'$,
\begin{align*}
&\left| \ell\big( y_i' f_{\Theta(k+1)}(\bx_i') \big) -  \ell\big( y_i' f_{\Theta^i(k+1)}(\bx_i') \big) \right| \le B_\ell'
\big( |f_{\Theta(k+1)}(\bx_i')|  + |f_{\Theta^i(k+1)}(\bx_i')| \big)
 \le 2B_\ell' B_b \sqrt p \left( \|\bc(0)\|_2
+ \eta T B_\ell' B_b \sqrt p \right).
\end{align*}
Hence,
\begin{align}\label{eq:gen-bad}
&\frac1n \sum_{i=1}^n
\E\big[ \left| \ell\big( y_i' f_{\Theta(k+1)}(\bx_i') \big)
- \ell\big( y_i' f_{\Theta^i(k+1)}(\bx_i') \big) \right| \mathbf 1_{\mathcal G_i^c} \big] \le 2B_\ell'B_b\sqrt p\,\varepsilon_0\Big(\sqrt{mp}+\sqrt{2\log(2/\delta)}+\eta T B_\ell'B_b\sqrt p\Big) \lesssim \frac{1}{\eta T},
\end{align}
where we used $\frac1n\sum_{i=1}^n\Pr_{S,\widetilde S,\mathcal B}(\mathcal G_i^c\mid\Theta(0))\le\varepsilon_0$, the bound on $\|\bc(0)\|_2$ on $\mathcal E_0$, and the definition of $\varepsilon_0$. Here, $mp\gtrsim\log(2/\delta)$ follows from $p\ge1$, $\rho\le\delta$ and the width condition $m\gtrsim\log(m/\rho)$. 

Finally, decomposing the right-hand side of \eqref{eq:ghost-identity} over $\mathcal G_i$ and $\mathcal G_i^c$, and combining \eqref{eq:gen-good} and \eqref{eq:gen-bad}, proves the desired result.
\end{proof}

Now, we combine Theorem~\ref{thm:opt-error} and Theorem~\ref{thm:generalization} to present the proof of Theorem~\ref{thm:population-risk}. 
\begin{proof}[Proof of Theorem~\ref{thm:population-risk}]
Let $\varepsilon_0$ and $\rho$ be defined as above, and construct $\mathcal E_S$ with  $\rho$.
Fix an initialization in the event $\mathcal E_0$ defined in the proof of Theorem~\ref{thm:generalization}, which satisfies $\Pr_{\Theta(0)}(\mathcal E_0)\ge1-\delta$.
Then,
\begin{align*}
\Pr_{S,\mathcal B}\big(\mathcal E_S^c\mid\Theta(0)\big)\le\rho\le\varepsilon_0
\quad\text{and}\quad
\|\bc(0)\|_2\le\sqrt{mp}+\sqrt{2\log(2/\delta)}.
\end{align*}

On the event $\mathcal E_S$, Theorem~\ref{thm:opt-error} gives
\[
\frac1T\sum_{t=0}^{T-1}
\mathcal L_S(\Theta(t))
\lesssim
\frac{\mathfrak C_S(\Theta^*)}{\eta T}.
\]
On $\mathcal E_S^c$, using the global bounds established in the proof
of Theorem~\ref{thm:generalization}, we have
\[ \|\bc(t)\|_2 \le \|\bc(0)\|_2 + \eta T B_\ell'B_b\sqrt p,\,  
|f_{\Theta(t)}(\bx)| \le B_b\sqrt p\,\|\bc(t)\|_2. \]
Since $\ell$ is $B_\ell'$-Lipschitz, we know
\begin{align*}
\mathcal L_S(\Theta(t))
&\le \ell(0) + B_\ell'B_b\sqrt p
\left( \|\bc(0)\|_2 + \eta T B_\ell'B_b\sqrt p \right).
\end{align*}
Decomposing according to $\mathcal E_S$ and $\mathcal E_S^c$ and taking expectation over $S$ and the mini-batch sampling therefore yields
\begin{align}\label{eq:exp-emp-risk}
\E_{S,\mathcal B}\Big[\frac1T\sum_{t=0}^{T-1}\mathcal L_S(\Theta(t))\Big] = \O\Big(\frac{\mathfrak C(\Theta^*)}{\eta T}+\frac{1}{\eta T}\Big),
\end{align}
where we used $\Pr_{S,\mathcal B}(\mathcal E_S^c\mid\Theta(0))\le\varepsilon_0$, the bound on $\|\bc(0)\|_2$ on $\mathcal E_0$, and the definition of $\varepsilon_0$, with the dependence on $p$ and fixed constants suppressed.

We next control the average generalization gap.
Since $S^i$ has the same distribution as $S$, the assumptions of the theorem also hold for the trajectories trained on the neighboring datasets, so that Theorem~\ref{thm:generalization} is applicable. 
Applying Theorem~\ref{thm:generalization}, for every $t=1,\ldots,T-1$,
\begin{align*}
    \E_{S,\mathcal B}
\big[ \mathcal L(\Theta(t)) &\, - \mathcal L_S(\Theta(t)) \big] =
 \O\Big( \frac{\eta}{n} \sum_{s=0}^{t-1} \E_{S,\mathcal B}
\left[ \mathcal L_S(\Theta(s)) \right] + \frac{1}{\eta T}\Big).
\end{align*}
Note $\E_{S,\mathcal B} \left[ \mathcal L(\Theta(0)) - \mathcal L_S(\Theta(0)) \right] =0.$
Averaging over $t=0,\ldots,T-1$ and using $\sum_{t=1}^{T-1}\sum_{s=0}^{t-1}\mathcal L_S(\Theta(s))\le T\sum_{s=0}^{T-1}\mathcal L_S(\Theta(s))$, we obtain
\begin{align}\label{eq:avg-gen-gap}
&\frac1T\sum_{t=0}^{T-1}
\E_{S,\mathcal B}\left[\mathcal L(\Theta(t))-\mathcal L_S(\Theta(t))\right]
=\O\Big(\frac{\eta T}{n}\E_{S,\mathcal B}\Big[\frac1T\sum_{t=0}^{T-1}\mathcal L_S(\Theta(t))\Big]+\frac{1}{\eta T}\Big).
\end{align}

Combining \eqref{eq:exp-emp-risk} and \eqref{eq:avg-gen-gap}, we obtain, on $\mathcal E_0$,
\begin{align*}
 \frac1T\sum_{t=0}^{T-1}
\E_{S,\mathcal B}\big[\mathcal L(\Theta(t))\big]
= \O\Big(\Big(1+\frac{\eta T}{n}\Big)\Big(\frac{\mathfrak C(\Theta^*)}{\eta T}+\frac{1}{\eta T}\Big)+\frac{1}{\eta T}\Big).
\end{align*}
Since $\Pr_{\Theta(0)}(\mathcal E_0)\ge1-\delta$, $\eta T\gtrsim n$ and $\mathfrak C(\Theta^*)\ge1$, it follows that, with probability at least $1-\delta$ over the initialization,
\begin{align*}
\frac1T\sum_{t=0}^{T-1}
\E_{S,\mathcal B}\big[\mathcal L(\Theta(t))\big]
= \O\Big(\frac{\mathfrak C(\Theta^*)}{n}\Big).
\end{align*}
This completes the proof.
\end{proof}

We finally prove Theorem~\ref{thm:population-ntk}.
\begin{proof}[Proof of Theorem~\ref{thm:population-ntk}]
As in the proof of Theorem~\ref{thm:opt-ntk}, applying
Lemma~\ref{lem:ntk-real} with $\epsilon=1/T$ yields a reference point
$\bar\Theta_T$ satisfying
\[
\mathcal L_S(\bar\Theta_T)\le \frac1T,
\qquad
\Lambda_{\bar\Theta_T}
= \|\bar\Theta_T-\Theta(0)\|_2
= \tau_T.
\]
By Assumption~\ref{ass:ntk}, the same construction applies to almost every dataset drawn from $\mathcal P^n$. 
Under the stated step-size and width conditions, the assumptions of
Theorem~\ref{thm:population-risk} are therefore satisfied with
$\Theta^*=\bar\Theta_T$.

Moreover,
\[
\mathfrak C_S(\bar\Theta_T)
= 2\eta T\mathcal L_S(\bar\Theta_T)
+\tau_T^2
\le 2\eta+\tau_T^2
\lesssim \tau_T^2.
\]
Therefore, Theorem~\ref{thm:population-risk} gives
\[
\frac1T\sum_{t=0}^{T-1}
\E_{S,\mathcal B}\big[\mathcal L(\Theta(t))\big]
=
\widetilde{\O}\Big(
\frac{ \tau_T^2}{n}
\Big)
=
\widetilde{\O}\Big(
\frac{1}{\gamma^2 n}
\Big).
\]
This completes the proof. 
\end{proof}

\begin{proof}[Proof of Corollary~\ref{cor:population-ntk-extreme}]
For part~(a), let $B=n$. Then $q_B=r_B=0$, the iterates are deterministic given $S$ and $\Theta(0)$, and a sufficiently small constant step size satisfies the step-size conditions of Theorem~\ref{thm:population-ntk}. As in the proof of Theorem~\ref{thm:population-ntk}, we take $\Theta^*=\bar\Theta_T$, so that $\mathfrak C(\bar\Theta_T)\lesssim\tau_T^2$. Fix an initialization in the event $\mathcal E_0$ defined in the proof of Theorem~\ref{thm:generalization}, which holds with probability at least $1-\delta$.

On $\mathcal E_S$, every iterate satisfies $\max_{j\in[m]}\|\bc_j(t)-\bc_j(0)\|_2\le1$, and so does every point on the segment $[\Theta(t),\Theta(t+1)]$. By Proposition~\ref{pro:smooth}, $\mathcal L_S$ is $C_{\sigma,b}p^2(p+1)$-smooth along these segments, and since $\eta$ is smaller than the inverse of this constant, $\mathcal L_S(\Theta(t))$ is non-increasing in $t$. Hence $\mathcal L_S(\Theta(T))\le\frac1T\sum_{t=0}^{T-1}\mathcal L_S(\Theta(t))$ on $\mathcal E_S$. On $\mathcal E_S^c$, we use the crude bound $\mathcal L_S(\Theta(T))\le\ell(0)+B_\ell'B_b\sqrt p(\|\bc(0)\|_2+\eta TB_\ell'B_b\sqrt p)$. Arguing as in the derivation of \eqref{eq:exp-emp-risk}, we obtain
\[
\E_S\big[\mathcal L_S(\Theta(T))\big]=\O\Big(\frac{\mathfrak C(\bar\Theta_T)+1}{\eta T}\Big).
\]
Moreover, Theorem~\ref{thm:generalization} with $k=T-1$, together with \eqref{eq:exp-emp-risk}, gives
\[
\E_S\big[\mathcal L(\Theta(T))-\mathcal L_S(\Theta(T))\big]
=\O\Big(\frac{\eta T}{n}\,\E_S\Big[\frac1T\sum_{t=0}^{T-1}\mathcal L_S(\Theta(t))\Big]+\frac{1}{\eta T}\Big)
=\O\Big(\frac{\mathfrak C(\bar\Theta_T)+1}{n}+\frac{1}{\eta T}\Big).
\]
Combining the above two bounds and using $\eta T\gtrsim n$ and $\mathfrak C(\bar\Theta_T)\ge1$ yields $\E_S[\mathcal L(\Theta(T))]=\O(\mathfrak C(\bar\Theta_T)/n)=\widetilde{\O}\big(\frac{1}{\gamma^2n}\big)$.

For part~(b), setting $B=1$ gives $q_B=r_B=1$. Hence, Theorem~\ref{thm:population-ntk} directly yields $\frac1T\sum_{t=0}^{T-1}\E_{S,\mathcal B}\big[\mathcal L(\Theta(t))\big]=\widetilde{\O}\big(\frac{1}{\gamma^2n}\big)$.
\end{proof}

\section{Conclusion}\label{sec:conclusion}
In this paper, we have developed a unified learning theory for mini-batch SGD with two-layer KANs, extending the analysis from full-batch GD in \cite{wang2026optimization} to arbitrary batch sizes. By controlling stochastic training trajectories and employing localized on-average argument stability, we established optimization and population risk guarantees under NTK separability with polylogarithmic network width requirements. Our results show that, while the leading-order risk bounds are uniform across batch sizes, the computational requirements depend substantially on the batch size. In particular, increasing the batch size reduces the sufficient iteration budget only up to a critical scale, beyond which larger batches increase the sample-gradient complexity bound without further improving the iteration complexity bound. Experiments on synthetic data and MNIST exhibit a similar two-regime behavior, consistent with our theoretical analysis. These findings highlight the importance of batch-size selection in balancing computational efficiency and learning guarantees.

Several questions remain open.
First, our analysis is restricted to two-layer KANs. Extending these guarantees to deeper architectures would be of interest.
Second, for $B<n$, our guarantees concern the trajectory-averaged risk, and establishing last-iterate guarantees remains an open question.
Finally, determining whether the batch-dependent step-size conditions and computational complexity bounds are tight, particularly the identified critical batch-size scale, is an important direction for future research.
   
\section*{Acknowledgment}
The authors used Claude and ChatGPT to assist with language editing and organizing the presentation of the manuscript, checking the proofs and numerically verifying constants in Section~\ref{proof}, verifying the bibliographic references and the descriptions of related work, and revising experimental code and the presentation of results in Section~\ref{sec:experiments}. All content was reviewed, revised and verified by the authors, who take full responsibility for the content of this paper.

\bibliography{learning}

\bibliographystyle{IEEEtran}

\end{document}